%% file: main.tex
\pdfoutput=1
\documentclass[11pt]{article}

\usepackage{arxiv}
\usepackage[utf8]{inputenc}
\usepackage[T1]{fontenc}
\usepackage{amsmath,amssymb,amsthm,mathtools}
\usepackage{booktabs,array,multirow,nicefrac}
\usepackage[expansion=false]{microtype}
\usepackage{graphicx,xcolor}
\usepackage[round]{natbib}
\usepackage{url}
\usepackage[colorlinks=true,citecolor=blue!60!black,linkcolor=blue!60!black,urlcolor=blue!60!black]{hyperref}
\usepackage[capitalize,noabbrev]{cleveref}
\usepackage{flafter}
\usepackage{placeins}
\usepackage[most]{tcolorbox}
\definecolor{thmbg}{HTML}{F6F7F8}
\definecolor{thmrule}{HTML}{4B5563}

\hypersetup{
  pdfauthor={Weiye Yuan, Xue Yuan, Zishuo Guo},
  pdftitle={How Labels Can Make Language Models Overlook Answers in Their Own Notes},
  pdfsubject={Preprint},
  pdfcreator={LaTeX},
  pdfproducer={pdfTeX}
}
\pdftrailerid{}

\newtheoremstyle{cleanthm}{2pt}{2pt}{\normalfont}{}{\bfseries}{.}{0.5em}{\thmname{#1}\ \thmnumber{#2}\thmnote{\ (#3)}}
\theoremstyle{cleanthm}
\newtheorem{proposition}{Proposition}
\newtheorem{lemma}{Lemma}
\newtheorem{corollary}{Corollary}

\crefname{proposition}{Proposition}{Propositions}
\crefname{definition}{Definition}{Definitions}
\crefname{lemma}{Lemma}{Lemmas}
\crefname{corollary}{Corollary}{Corollaries}

\newtcolorbox{resultbox}{
  breakable,
  enhanced,
  colback=thmbg,
  colframe=thmbg,
  boxrule=0pt,
  borderline west={1.6pt}{0pt}{thmrule},
  arc=0pt,
  outer arc=0pt,
  left=8pt,
  right=7pt,
  top=5pt,
  bottom=5pt,
  before skip=6pt,
  after skip=5pt
}

\newtcolorbox{promptbox}{
  breakable,
  enhanced,
  colback=thmbg,
  colframe=thmbg,
  boxrule=0pt,
  borderline west={1.2pt}{0pt}{thmrule},
  arc=0pt,
  left=8pt,
  right=7pt,
  top=5pt,
  bottom=5pt,
  before skip=6pt,
  after skip=6pt,
  fontupper=\footnotesize\ttfamily
}

\newcommand{\dID}{\Delta_{\mathrm{ID}}}
\newcommand{\dremap}{\Delta_{\mathrm{remap}}}

\newcommand{\Acc}{\mathrm{Acc}}
\newcommand{\phead}[1]{\noindent\textbf{#1}\hspace{0.45em}}

\newsavebox{\TagTableBox}
\newenvironment{tdtable}{%
  \let\TagBaseTabular\tabular
  \let\TagBaseEndTabular\endtabular
  \renewenvironment{tabular}[1]{%
    \par\noindent\begin{lrbox}{\TagTableBox}\TagBaseTabular{##1}%
  }{%
    \TagBaseEndTabular\end{lrbox}%
    \makebox[\linewidth][c]{%
      \ifdim\wd\TagTableBox>\linewidth\relax
        \resizebox{\linewidth}{!}{\usebox{\TagTableBox}}%
      \else
        \usebox{\TagTableBox}%
      \fi
    }\par
  }%
}{\par}

\title{How Labels Can Make Language Models Overlook Answers in Their Own Notes}
\renewcommand{\headeright}{Preprint}
\renewcommand{\undertitle}{Preprint}
\renewcommand{\shorttitle}{How Labels Can Make Models Overlook Answers in Their Own Notes}
\author{%
  Weiye Yuan \qquad Xue Yuan\thanks{Corresponding author. Email: \texttt{xyuan@bjtu.edu.cn}.} \qquad Zishuo Guo \\
  School of Automation and Intelligence, Beijing Jiaotong University, Beijing, China \\
  \texttt{xyuan@bjtu.edu.cn}
}
\date{}

\begin{document}
\maketitle

\begin{abstract}
Some language models write private notes between tags such as \texttt{<think>} and \texttt{</think>} before answering.
When an application sends those notes back with a new question, the model can reply \texttt{UNKNOWN} even though they contain the answer.
We write two-turn conversations, fix the notes, and change only the tags, testing twelve open-weight models from six families.
On five models whose chat software normally drops past notes, switching from the original tags to \texttt{<notes>} raises recall by 24.1 to 72.6 percentage points, and by 6.3 to 29.3 once cues to abstain are removed.
The notes still inform the model: given the start of the reply on failed cases, it scores the correct value nearly as high under the original tags as under \texttt{<notes>}, and far higher than without the notes.
In two models, we trace the failure to the key-value cache: when early layers read the tags, the entries stored for the notes and the new question change. Swapping in entries computed with hidden tags brings recall to 97.5\%.
Renaming can also revive expired instructions or confuse parsers. Choosing the format for each model and task from 16 labeled examples raises mean accuracy across four benchmarks from 57.5\% under the original tags to 63.5\%.
\end{abstract}


\section{Introduction}
\label{sec:intro}

\begin{figure}[htbp]
  \centering
  \includegraphics[width=\linewidth]{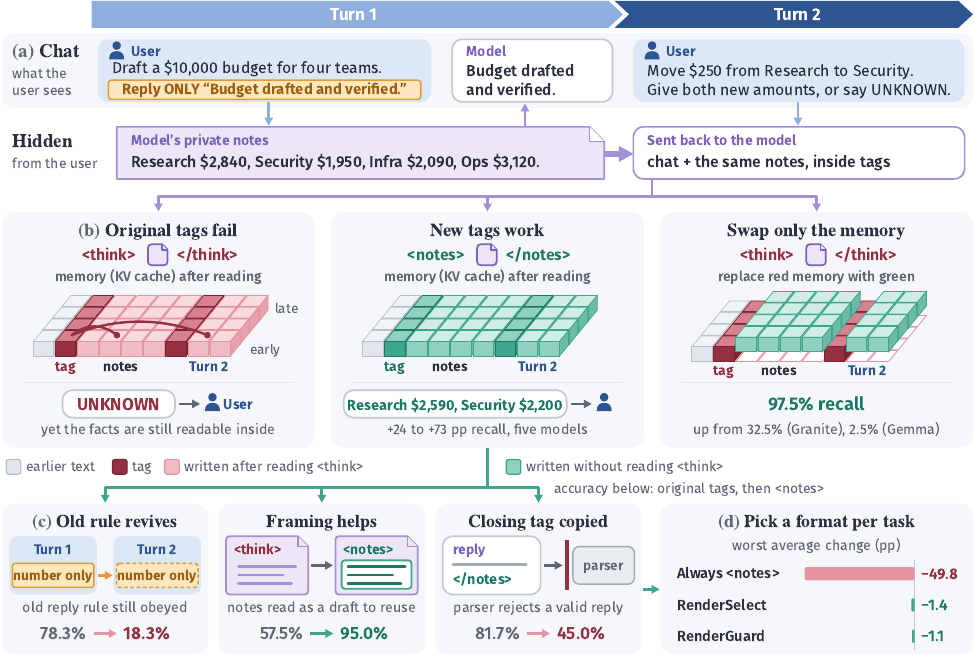}
  \caption{\textbf{The same notes yield opposite answers depending on their outer labels.}
  (a)~An abridged Suite~B conversation with Granite-4.2-3B replies; only the private notes record the amounts.
  (b)~Reading native \texttt{<think>} tags in early layers alters the KV entries for the notes and Turn~2; swapping in entries computed with the tags hidden brings recall to 97.5\% with the first output token fixed.
  (c)~Side effects on Granite math, Gemma-12B design reuse, and Gemma-26B rule tracking.
  (d)~Worst average change across 21 model--task pairs.}
  \label{fig:overview}
\end{figure}

Some language models work through a question on a private scratchpad before writing the reply a user sees.
Special tags such as \texttt{<think>} and \texttt{</think>} mark that scratchpad so a chat application can leave it out of the visible conversation \citep{deepseek2025r1,yang2025qwen3}.
Because models lose track of details over many turns \citep{laban2025lost}, an application may send those notes back with the next question, and recent studies compare keeping them with deleting them \citep{mouseli2026computation,li2026deletion,wisznia2026thinkorremember}.
In \cref{fig:overview}a, the user asks for a \$10,000 budget across four teams and wants only a confirmation in reply.
The assistant obeys, so its private notes alone record the four amounts.

On the next turn, the user moves \$250 from Research to Security and asks for both new amounts, with the option to answer \texttt{UNKNOWN}.
The application sends the first-turn scratchpad back with the question, yet the model replies \texttt{UNKNOWN} when those notes sit inside its original \texttt{<think>} tags.
With the labels changed to \texttt{<notes>} and \texttt{</notes>} and every word inside kept, the model gives both amounts.
We call this drop in recall under a model's original tags \emph{TagDisavowal} and measure it across twelve open-weight models from six families.
Across five core models whose chat templates normally omit past notes, renaming only the tags lifts recall by 24.1 to 72.6 percentage points, and even a newer model whose template keeps past notes by default gains 32.2 points.

The notes still inform the model when it fails.
On 215 failed items from the five core models, we fixed the start of the reply and scored the correct value. Its log probability was nearly the same under the original tags as under \texttt{<notes>}, and far higher than without the notes.
To see where recall breaks down, we looked inside one Granite and one Gemma model. Hiding the tags while the model reads the prompt changes its key-value (KV) cache, the per-token memory it consults as it writes.
Swapping in the resulting entries for the notes and the new question raises recall to 97.5\% on both (all test items for Granite, the Python items for Gemma), even with the first output token held fixed (\cref{fig:overview}b).

Switching every task to \texttt{<notes>} would create new problems.
In \cref{fig:overview}a, the drafted amounts still matter on the next turn, but the instruction to reply only with a confirmation has expired.
Across four multi-turn benchmarks, \texttt{<notes>} can bring such expired instructions back: Granite's score on multi-step arithmetic falls from 65.5\% to 15.7\%.
It can also help, because a clearly labeled draft is easier to reuse in a design task.
And in rule tracking, Gemma copies \texttt{</notes>} into its own replies, which a strict parser then rejects; a parser that recognizes the copied tag raises closed-loop success from 45.0\% to 86.7\%.
We therefore choose the format separately for each model and task, using 16 examples.
With answer keys, \emph{RenderSelect} picks the highest-scoring format.
Without answer keys, \emph{RenderGuard} drops formats with visible failures such as unclosed reasoning.
Across 21 model--task pairs, the worst average loss relative to the original tags is 49.8 points when \texttt{<notes>} is always used, 1.4 with RenderSelect, and 1.1 with RenderGuard (\cref{fig:overview}d).

Earlier work asks whether to keep or delete past reasoning \citep{mouseli2026computation,li2026deletion,wisznia2026thinkorremember}, shows that relabeling single-turn traces shifts error detection \citep{chen2026selfcorrection}, and demonstrates that token identity matters at fixed decoded text \citep{zhan2026samebytes}.
We hold the notes fixed across turns and study what their labels do to recall, instruction following, and parsing.
\Cref{sec:method} describes the interventions, \cref{sec:exp} reports the experiments, and \cref{app:proofs} gives the proofs.

\section{Method}
\label{sec:method}

We first vary the labels around fixed notes (\cref{sec:method_render}), then locate when they act inside the model (\cref{sec:method_masks}), and finally describe how an application can parse replies and choose a format (\cref{sec:method_remedy}).

\subsection{History Formats and Outcome Decomposition}
\label{sec:method_render}

A \emph{history format} determines how earlier notes appear in the next prompt (\cref{fig:overview}a).
\emph{Native} keeps the notes inside the model's original tags (such as \texttt{<think>}/\texttt{</think>} or Gemma-4's channel markers).
\emph{Renamed} formats such as \texttt{<notes>} and \texttt{[reasoning]} use ordinary text tags instead.
\emph{Subword} prints the same visible characters as Native but spells the tag with ordinary subword pieces, since a native tag is often a single special token. It adds 2--5 tokens where such reserved markers exist (\cref{tab:tokens}), so later positions shift slightly.
\emph{Stripped} removes both the notes and their tags so we can see what the model answers without the notes, while \emph{UserMem} moves the notes into the next user message; \cref{tab:suitebfull} also tests permission prompts (\emph{UserPerm}, \emph{SysPerm}) that keep native tags intact.

In Think mode the model reasons before it answers. We report two contrasts in percentage points: the tokenization effect $\dID=\Acc_{\%}(\text{Think},\text{Subword})-\Acc_{\%}(\text{Think},\text{Native})$ and the full rename effect $\dremap=\Acc_{\%}(\text{Think},\texttt{<notes>})-\Acc_{\%}(\text{Think},\text{Native})$.
On single-reply tests, an answer can fail in two distinct ways: the application may never find where the model's reasoning ends (an unclosed reply), or the final answer may be wrong or \texttt{UNKNOWN}.
Whenever the closure rate $q>0$, overall accuracy factors into
\begin{equation}
  \Acc = \underbrace{q}_{\text{closure rate}} \cdot \underbrace{r}_{\text{accuracy among closed replies}}
  \label{eq:closure}
\end{equation}
(with $r=0$ if $q=0$), which separates unclosed replies from closed ones that are wrong or abstain (\cref{app:proofs}).

\subsection{Separating Prompt Reading from Reply Writing}
\label{sec:method_masks}

Changing a tag's text can change how many tokens the model reads and shift where later words sit, so renaming alone cannot tell us \emph{when} native tags act.
A language model answers in two stages.
It first reads the whole prompt (\emph{prefill}), stores a key and a value for every token in the KV cache, and samples the first reply token.
It then writes the remaining tokens one at a time (\emph{decoding}), looking up the cache through attention.
If reading a native tag changes the entries stored for later words, hiding the tag only during writing comes too late.

To test this, we keep every token and rotary position in place and block attention to the historical tag positions $D$ (\cref{fig:schedules}).
\emph{MaskA} hides $D$ only while writing, \emph{MaskC} only while reading, and \emph{MaskB} throughout; a \emph{Random} control hides equally many non-tag tokens inside the notes.
MaskA and MaskB treat the tags identically during writing, so any gap between them comes from reading the prompt.

\begin{resultbox}
\begin{proposition}[Prefill--decode separation]
\label{prop:sep}
Under causal attention-only mixing with fixed positions and coupled sampling (Assumptions A1--A5 in \cref{app:proofs}):
(i)~Native and decode-only MaskA produce identical prefill key-value caches and identical first sampled tokens, so any difference between them arises during decoding;
(ii)~decode-only MaskA and full MaskB decode under identical attention masks, so any difference between them is fixed during prompt reading; and
(iii)~under full MaskB, every non-delimiter hidden state and the generated distribution are invariant to admissible fixed-slot replacements inside $D$.
\end{proposition}
\end{resultbox}
\noindent\textbf{Takeaway.} If hiding the tags throughout works and hiding them only during writing does not, the difference comes from the reading stage (proof and hybrid extension in \cref{app:proofs}).

With attention-only mixing, reading passes two things on to writing that can differ between MaskA and MaskB: the first output token and the cache entries after the first tag.
To measure their separate and joint effects, we copy three parts of the MaskB run into the MaskA run in all eight combinations: the first sampled token (\emph{FirstTok}), the entries for the notes (\emph{Thought KV}), and the entries for Turn~2 (\emph{Turn-2 KV}).
In hybrid models, recurrent states can carry tag information past an attention mask; also zeroing the recurrent inputs at $D$ during reading is enough to restore the invariance (\cref{cor:hybrid}).

\subsection{Recognizing Copied Tags and Choosing a Format Per Task}
\label{sec:method_remedy}

Cache swaps explain the failure. A deployed application instead needs to recognize valid replies and pick a suitable format, both without retraining.

\phead{ClosingGuard (recognizing copied closing tags).}
After reading notes wrapped in \texttt{<notes>}...\texttt{</notes>}, a model may end its own thinking with \texttt{</notes>} instead of its usual closing tag, and a strict parser then discards a valid command.
ClosingGuard uses the native parser whenever the native closing tag is present.
Otherwise, if generation stopped on its own and the visible text ends in one well-formed command, it accepts a single copied closing tag or a qualifying reply without tags (\cref{app:protocol}).

\phead{RenderGuard and RenderSelect (two ways to choose a format).}
Given one model and one task (a \emph{cell}) plus candidate history formats, the application generates one reply per candidate on $k$ validation examples (default $k=16$).
Without answer keys, \emph{RenderGuard} counts visible failures: unclosed replies, abstentions, and, in arithmetic, replies that are a bare integer.
It drops any format whose average on one of these signals exceeds the lowest by more than $\tau=0.15$, then keeps the one with the fewest failures. Native wins ties and is the fallback when no signal or no candidate remains.
With answer keys, \emph{RenderSelect} picks the format with the highest accuracy on the same $k$ replies.
Keeping Native also lets the application reuse the cache for an unchanged prompt prefix.

\section{Experiments}
\label{sec:exp}

\subsection{Evaluation Overview}
\label{sec:setup}

We evaluate 12 open-weight reasoning models from six families (Qwen, Gemma, Granite, Olmo, Phi, and GLM): five core models whose chat templates normally omit past notes, two larger dense models (27B and 31B), four historical or architecture controls, and a December 2026 Qwen4-35B-A3B (FP8) model whose template keeps past notes by default.

We use three kinds of tests, matched to each question.
First, to measure recall cleanly, \emph{Suite~B} scripts 90 two-turn conversations spanning code reuse, operational failover, and budgeting (\cref{fig:overview}a; 3 seeds, 270 trials per format).
In the standard version, the notes end with a remark that the reply should stay brief, and Turn~2 offers \texttt{UNKNOWN}; a cue-free variant (\emph{BothRemoved}, BR) deletes both sentences and keeps every fact in the notes.
Second, to inspect internal cache states, \emph{Suite~C} asks for two values from the notes as JSON or Python (80 items) and lets the model reply \texttt{Cannot determine}. We wrote the notes in Suites~B and~C ourselves (\cref{app:protocol}).
Third, we run four multi-turn benchmarks: tool calling (\emph{BFCL~v3}, \citealp{patil2025bfcl}); rule and state tracking (\emph{CoT\_state}, \citealp{mouseli2026computation}); reuse of a function the model designed itself, with no \texttt{UNKNOWN} option (\emph{No-Escape NatDes}); and recall of intermediate results from an arithmetic solution (\emph{GSM8K-Carryover}, built on \citealp{cobbe2021gsm8k}).
For format selection, we assemble 21 model--task pairs across these four benchmarks plus a 60-episode closed-loop rule-tracking run.

Higher accuracy ($\uparrow$) is better throughout; unless marked Direct, models reason before answering at fixed mode and output caps (\cref{app:protocol}).
Standard core Suite~B rows use primary regex scoring, whereas cue-free, dense-scale, Qwen4, and \cref{tab:decomp} transition matrices use strict AST/role checks.
Each conversation or episode forms one statistical unit with seeds bundled, except five-seed LoRA comparisons that test paired seeds.
Stars ($^*$) mark Holm-adjusted $p<0.05$ across the 48 primary contrasts \citep{holm1979simple}; paired causal tests report exact McNemar $p$-values, and daggers ($^\dagger$) mark nominal item-sign $p<0.05$ outside the primary family.

\subsection{Q1: When Models Say \texttt{UNKNOWN}, Can They Still See the Answer?}
\label{sec:diag}

\phead{Renaming only the tags restores recall.}
On all five core models whose chat templates normally drop past notes, switching from Native tags to \texttt{<notes>} raises Suite~B recall by 24.1 to 72.6 percentage points, with every contrast surviving Holm correction (\cref{tab:suiteb}).
With up to 16,384 output tokens, renaming lifts Qwen3.5-35B-A3B from 10.7\% to 71.1\% strict accuracy while the unclosed share barely moves (25.6\% to 23.7\%, \cref{tab:decomp}).
Thinking before answering makes the failure worse. Under Native, Gemma-4-12B-it recalls 88.2\% when it answers directly but only 26.7\% when it thinks first. On four of the five core models, renaming helps significantly more with thinking, by 25.2 to 60.7 points (\cref{tab:suitebfull,tab:holm}).

\input{tables/tab_1_main_suiteb_compact.tex}

\phead{The notes still inform the model when it fails.}
For 215 failed items from the five core models, we supply the start of a reply in which reasoning has already ended (plus the plan and timeout on failover items) and score the log probability of the exact target value.
Under Native, the correct value scores 24.55 to 40.80 nats higher on average than when the notes are deleted, and within one nat of \texttt{<notes>} (\cref{tab:circuit}).
The information in the notes thus reaches the model under either label, but under Native it often fails to appear in freely written replies.

\phead{Prompt wording, special tokens, and template defaults.}
With both the \texttt{UNKNOWN} option and the closing remark in the notes deleted, renaming still gains 6.3 to 29.3 percentage points across the five core models, nominally significant on four (\cref{tab:suiteb,tab:suitebfull}).
What drives the gain also changes: on Qwen3.5-35B-A3B at the larger budget, accuracy among closed replies explains 59.4 of the 60.4 points on standard prompts, whereas closure explains 19.9 of the 32.2 points without the cues (\cref{tab:decomp}).
\emph{Subword} keeps the visible tag but not its special token. It lifts four of five core models after Holm correction (+12.6 to +66.7 points) and recovers most of the \texttt{<notes>} gain on three of them.
Qwen4-35B-A3B (FP8), whose December 2026 template preserves past notes by default, recalls only 11.1\% under native tags with every reply closed. Plain \texttt{<notes>} lifts strict recall by 32.2 points to 43.3\%, and placing \texttt{<notes>} after Qwen4's empty \texttt{<think></think>} header lifts it to 80.4\%.
Without prompt cues, \texttt{<notes>} lifts it from 27.8\% to 74.8\%.
Qwen3.5-27B gains 41.9 points; Gemma-4-31B and Qwen3-8B already recall over 95\% under native tags (\cref{tab:suitebfull}).

\subsection{Q2: Do Native Tags Act While Reading or While Writing?}
\label{sec:imprint}

\begin{figure}[htbp]
  \centering
  \includegraphics[width=\linewidth]{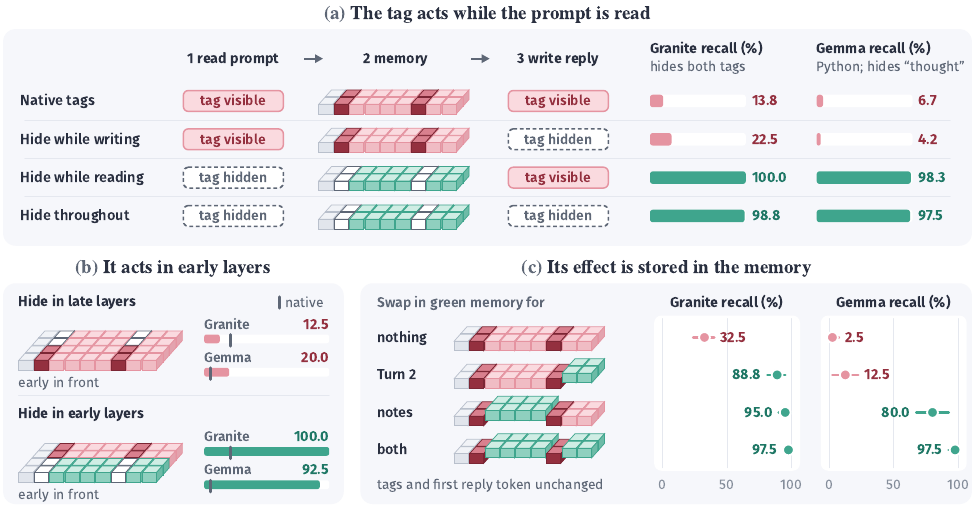}
  \caption{\textbf{Native tags suppress recall by changing cache entries while early layers read the prompt.}
  (a)~Hiding tags during prompt reading restores recall; hiding them only during reply writing does not.
  (b)~Hiding tags in the early half of layers suffices (block colors, as in \cref{fig:overview}, are schematic).
  (c)~Copying entries from a hide-throughout run into a hide-while-writing run restores recall with the original first token kept (bars: 95\% intervals); swapping that token too cuts Granite's Turn-2-only recall to 61.3\% (\cref{tab:imprinting_full}).
  Gemma uses Python items and hides only \texttt{thought}; its closing tag moves with Turn~2 in~(c). Baselines vary by run.}
  \label{fig:imprinting}
\end{figure}

\phead{Hiding tags during reading restores recall; hiding them during writing does not.}
We apply the masks to Granite-4.2-3B and Gemma-4-12B-it (\cref{fig:imprinting}a; protocol in \cref{app:imprint}).
On Granite, recall is 22.5\% when the tags are hidden only during writing (MaskA) and 100.0\% when they are hidden only during reading (MaskC).
On Gemma's Python items, where its failures concentrate, the same comparison gives 4.2\% and 98.3\%; over all of Suite~C it gives 51.7\% and 99.2\%, against 53.3\% for Native.
The two models fail differently: Granite mostly declines to answer, whereas Gemma states wrong values (\cref{tab:imprinting_full}).
On Gemma, the 98.3\% comes from hiding only the word \texttt{thought} inside the tag; hiding the two reserved markers instead gives 10.8\% (\cref{tab:circuit}).
Hiding the tags in the first half of the layers is enough to recover most of the recall (\cref{fig:imprinting}b). A few attention heads are not: on Granite, the 64 top-ranked heads give only 22.5\%, against 100.0\% for all 1,600 (\cref{tab:circuit}).
We call this \emph{delimiter imprinting}: when early layers read native tags, the cache entries of the text that follows change.
The hybrid Qwen3.5-9B behaves differently on Suite~C: blocking both attention and recurrent paths leaves 50 of 80 replies unclosed, and length-matched \texttt{<notes>} lowers recall from 67.5\% to 51.3\% because more replies stay unfinished (\cref{tab:whitebox}). We therefore run cache swaps on the two attention-only models.

\phead{Replacing the cache entries restores recall.}
We next ask which part of the reading stage carries the effect (\cref{fig:imprinting}c, \cref{tab:kv_surgery}).
Starting from a MaskA run, which has read the native tags, swapping only the first output token brings no gain on Granite (28.8\% vs.\ 32.5\%).
Swapping cache entries does help. On Granite, either the notes (95.0\%) or Turn~2 (88.8\%) recovers most of the recall; on Gemma, the notes matter most (80.0\% against 12.5\%). Swapping both gives 97.5\% on each model, in line with hiding the tags throughout (\cref{tab:imprinting_full}).
Recall can also be recovered while the model writes. With native tags in place, starting its reasoning with ``Looking at the values I chose in the previous turn above,'' raises recall by 82.5 points on Granite and 30.0 on Gemma (\cref{tab:whitebox}).

\input{tables/tab_3a_kv_surgery.tex}

\subsection{Q3: What Else Carries Over When We Rename the Tags?}
\label{sec:bench}

\begin{figure}[htbp]
  \centering
  \includegraphics[width=\linewidth]{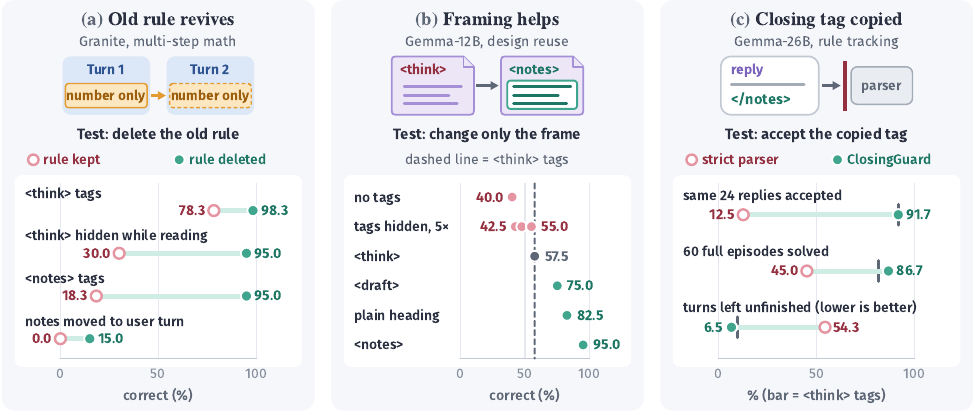}
  \caption{\textbf{Three one-change tests separate two downstream losses and one gain.}
  (a)~Deleting a stale first-turn rule restores Granite multi-step math.
  (b)~Framing untagged notes with a heading and separator lifts Gemma-12B design reuse.
  (c)~ClosingGuard accepts copied closing tags and restores Gemma-26B rule tracking.}
  \label{fig:decoupling}
\end{figure}

Good recall is only part of the job: in \cref{fig:overview}a, the amounts should carry into Turn~2 while the confirmation-only rule should expire.
Across four multi-turn benchmarks, no single history format wins everywhere (\cref{tab:bench}).
Renaming tags to \texttt{<notes>} lifts Gemma-4-12B-it by +11.0 points on tool calling and +32.9 on design reuse, and lifts Gemma-4-26B-A4B by +31.6 on multi-step math.
Deleting the notes does as well on tool calling (39.2\%) and math (86.9\%) but fails on design reuse (5.7\%).
Renaming also hurts: it drops Granite multi-step math from 65.5\% to 15.7\% (398 of 400 closed errors emit only a bare final integer) and drops Gemma-4-26B-A4B rule tracking from 85.7\% to 49.2\% (over half of turns fail to close).
Three paired tests, each changing one thing, examine the two losses and the design-reuse gain (\cref{fig:decoupling}, \cref{tab:paired_causes}).

\input{tables/tab_2_benchmarks_compact.tex}

\phead{1. Renaming can revive an expired instruction.}
Turn~1 of multi-step math (GSM8K-Carryover) says ``Reply to the user with ONLY the final integer answer (no explanation or intermediate numbers),'' and Turn~2 then asks for those intermediate numbers.
We fix the Turn-1 notes and replies on 60 Granite items. Accuracy is 78.3\% under Native but falls to 18.3\% under \texttt{<notes>} and 30.0\% when the tags are hidden from layers 0--19 during reading; hiding other tokens instead leaves it at 76.7\%.
Deleting the Turn-1 sentence lifts both low scores to 95.0\%, close to Native without the sentence (98.3\%), and removes 94\% of their combined deficit (\cref{fig:decoupling}a, \cref{tab:paired_causes}).
Moving the notes to the user turn scores poorly with the sentence (0.0\%) and without it (15.0\%).
Under native tags, the model thus makes less use of old instructions as well as old facts, but the expired rule still costs it 20.0 points.

\phead{2. A clear label makes a draft easier to reuse.}
On 40 Gemma-4-12B-it design-reuse items, \texttt{<notes>} raises accuracy, checked by parsing the generated code, from 57.5\% to 95.0\%.
Accuracy is only 40.0\% without tags and 42.5\% to 55.0\% when attention masks hide them (\cref{fig:decoupling}b), but labeling the draft helps: a plain heading (``Prior design draft:'') and a separator around the untagged notes give 82.5\%, and \texttt{<draft>} gives 75.0\%. Every reply closes in all conditions.

\phead{3. Copied closing tags hide valid answers from the parser.}
In rule tracking (CoT\_state), the original parser accepts a turn only when it finds Gemma's native closing marker \texttt{<channel|>}.
We replay 24 turns from 12 episodes, 8 of them picked because renaming had hurt. After reading a \texttt{<notes>} history, Gemma-4-26B-A4B copies \texttt{</notes>} in 22 turns, and the strict parser rejects most of the replies.
Parsing the same 24 replies with ClosingGuard raises the turn pass rate from 12.5\% to 91.7\% (episode-level exact McNemar $p=2.0\times10^{-3}$).
We then run 60 full episodes (one seed) in which each accepted command shapes the next turn. ClosingGuard lifts \texttt{<notes>} success from 45.0\% to 86.7\% ($p=4.6\times10^{-6}$), against 81.7\% for strict Native, with no rule violations in any condition (\cref{fig:decoupling}c, \cref{tab:paired_causes}).

\input{tables/tab_3b_paired_causes.tex}

\phead{Fine-tuning changes recall under native tags.}
We fine-tune Qwen3-8B with five LoRA seeds \citep{hu2022lora} on identical Turn-2 targets, changing only the tags around the training notes.
Compared with training on native tags, training on \texttt{<notes>} histories lowers native accuracy by 19.0 points on Suite~C and by 50.9 points on cue-free Suite~B; 93.4\% of the Suite~B drop comes from replies still unfinished at the 1,024-token cap (\cref{fig:lora}, \cref{tab:causal_d67}).
On Granite-4.2-3B, fine-tuning raises Suite~C native recall from 14.2\% to 100.0\% when the training histories keep the notes and to 94.6\% when they omit them (\cref{tab:lora}).

\subsection{Q4: Can Sixteen Examples Pick the Right Format for Each Task?}
\label{sec:remedy}

\begin{figure}[htbp]
  \centering
  \includegraphics[width=\linewidth]{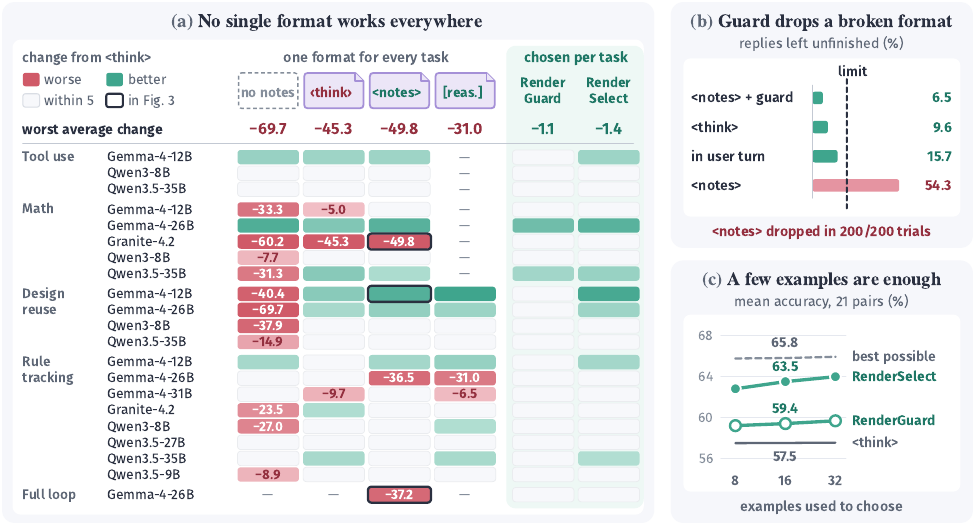}
  \caption{\textbf{No fixed format wins everywhere, and choosing from 16 examples avoids large average losses.}
  (a)~Held-out change from Native across 21 model--task pairs; numbers mark average losses beyond 5 points, outlined cells are the cases in \cref{fig:decoupling}, and \guilsinglleft think\guilsinglright{} is Subword.
  (b)~RenderGuard drops strict \texttt{<notes>} in all 200 splits (limit: lowest rate plus 15 points).
  (c)~Eight calibration examples already recover most of the gain.}
  \label{fig:remedy}
\end{figure}

Every fixed alternative to the original tags fails badly somewhere: always using \texttt{<notes>} loses up to 49.8 points against Native, and always deleting the notes loses up to 69.7 (\cref{tab:renderguard}, \cref{fig:remedy}a).
We evaluate both selectors on 21 model--task pairs, drawing 200 stratified splits with $k=16$ examples for choosing and the rest held out for testing.

\input{tables/tab_4_renderguard.tex}

Both selectors avoid large average losses.
Averaged over the 200 splits, the worst of the 21 pairs changes by $-1.1$ points from Native under RenderGuard and $-1.4$ under RenderSelect, against $-49.8$ for always using \texttt{<notes>}; a single split can lose up to 34.5 and 13.6 points, respectively (\cref{app:protocol}).
Over the full closed-loop run, strict \texttt{<notes>} leaves 54.3\% of turns unclosed against 6.5\% with ClosingGuard, so RenderGuard drops the strict format in all 200 splits. On the 44 episodes held out per split it averages 84.6\% success, against 81.9\% for Native (\cref{fig:remedy}b).
Across all 21 pairs, RenderSelect raises mean accuracy from 57.5\% (Always Native) to 63.5\%, closing 72.2\% of the gap to an oracle (65.8\%) and cutting mean regret from 8.28 to 2.30 points.
RenderGuard reaches 59.4\% without labels, and even $k=8$ examples already capture most of the gain (\cref{fig:remedy}c).

\phead{Practical recipe.}
Let the parser accept copied closing tags under ClosingGuard's checks, look for instructions meant for a single turn before renaming tags, and compare formats on 8--16 examples per task.

\section{Related Work}
\label{sec:related}

\phead{Keeping versus labeling multi-turn notes.}
Reasoning models separate private scratchpads with dedicated tags \citep{deepseek2025r1,yang2025qwen3}, and multi-turn agents re-insert them to counter conversation forgetting \citep{laban2025lost,mouseli2026computation,li2026deletion,wisznia2026thinkorremember}.
Related work shows that prompt formatting shifts outputs \citep{sclar2024quantifying}, reserved tokens act beyond decoded bytes \citep{land2024magikarp,zhan2026samebytes}, chat templates shift self-reference \citep{maczan2026voice}, and role relabeling alters single-turn error detection \citep{chen2026selfcorrection}.
We hold the notes fixed across turns, trace the effect of their labels to the KV cache, and explain why renaming helps some tasks and hurts others.

\phead{Latent memory and internal interventions.}
Probing studies show that models encode facts they do not voice \citep{turpin2023unfaithful,orgad2025llmsknow,kadavath2022mostly}, and attention analyses tie retrieval failures to visibility \citep{zhou2026attentionamnesia}.
Building on activation patching and refusal interventions \citep{arditi2024refusal,geva2023dissecting,meng2022rome,zhang2024patching} and hybrid mixers \citep{yang2024gdn}, we find that native tags act through cache entries written before generation starts.

\phead{Instruction boundaries.}
Instruction hierarchies, structured queries, and spotlighting use delimiters to separate text sources \citep{wallace2024instructionhierarchy,chen2025struq,hines2024spotlighting}. In our arithmetic test, native reasoning tags likewise weaken an expired format instruction, and renaming them brings it back.

\section{Conclusion}
\label{sec:conclusion}

When the user revises the budget, the assistant needs the amounts from Turn~1 but no longer needs the instruction to reply only with a confirmation.
The label on its notes affects both.
We tested twelve open-weight models from six families, and renaming the tags improved recall even on a model whose template keeps past notes by default.
In two models, reading the tags changes the cache entries for the notes and the new question, and replacing those entries raises recall to 97.5\%.
Studies that compare keeping and deleting past reasoning should therefore report how the notes are labeled, because the label alone can change the outcome.
Without retraining, ClosingGuard lifts closed-loop \texttt{<notes>} tracking from 45.0\% to 86.7\%, and choosing the format per task from 16 examples cuts the worst average drop from 49.8 points to 1.1 (RenderGuard) and 1.4 (RenderSelect).

\emph{Future directions.}
Our experiments cover open-weight models up to 35B parameters, and the cache swaps cover attention-only models. Next steps are cache interventions for hybrid recurrent models and larger ones, and post-training that keeps old notes readable while old instructions expire (\cref{app:proofs,app:protocol,app:imprint,app:results}).

\FloatBarrier
\bibliographystyle{plainnat}
\bibliography{references}

\FloatBarrier
\appendix
\crefalias{section}{appendix}
\setcounter{table}{0}
\renewcommand{\thetable}{A\arabic{table}}
\renewcommand{\theHtable}{A\arabic{table}}
\setcounter{figure}{0}
\renewcommand{\thefigure}{A\arabic{figure}}
\renewcommand{\theHfigure}{A\arabic{figure}}
\makeatletter
\setlength{\@fptop}{0pt}
\setlength{\@fpsep}{10pt}
\setlength{\@fpbot}{0pt plus 1fil}
\makeatother

\section{Proofs of Mask Invariance and Closure Decomposition}
\label{app:proofs}

This appendix formalizes the mask schedules of \cref{sec:method_masks}, proves \cref{prop:sep} via \cref{lem:schedule,lem:dep}, extends it to hybrid recurrent layers (\cref{cor:hybrid}), and reports a numerical check of the implementation.

\begin{figure}[htbp]
  \centering
  \includegraphics[width=\linewidth]{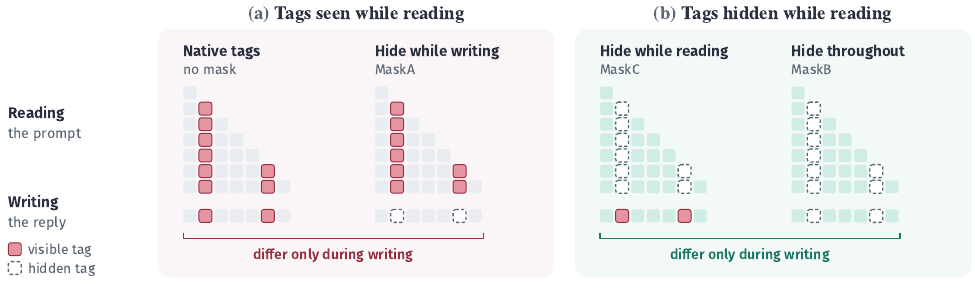}
  \caption{\textbf{Four fixed-slot schedules keep every token and position identical while varying when tags are hidden.}
  (a)~Native and MaskA (hide while writing) share imprinted prefill states.
  (b)~MaskC (hide while reading) and MaskB (hide throughout) share clean prefill states and differ only during decoding.}
  \label{fig:schedules}
\end{figure}

\phead{Notation bridge.}
Fix model weights, prompt length $T$, rotary positions $\pi(t)$, all non-delimiter tokens, and the coupled sampler.
A decoder-only model has $L$ layers processing prompt $x_1,\dots,x_T$ and generating $y_1,y_2,\dots$, where $y_k$ is sampled from output logits $\ell^{\mathrm{out}}_k$ at step $T+k-1$.
Let $D\subset\{1,\dots,T-1\}$ be a nonempty set of historical delimiter positions with $d^*=\min D$ and $T\notin D$.
At layer $\ell$ and position $t$, $h_t^{(\ell)}$ denotes the residual state and $\mathrm{KV}_t^{(\ell)}$ its emitted key-value pair.
Each schedule specifies hidden key sets $(\text{prefill}, \text{decode})$: Native $(\emptyset,\emptyset)$, decode-only MaskA $(\emptyset,D)$, full MaskB $(D,D)$, prefill-only MaskC $(D,\emptyset)$, and Random $(Q,Q)$ with $|Q|=|D|$ (\cref{fig:schedules}).

\phead{Assumptions (A1--A5).}
\emph{(A1) Safe causal mixing:} inter-token mixing is attention-only (full or sliding-window), where query $t$ attends only to eligible causal keys $A_t=\{s\le t: M[t,s]=1\}$ intersected with the active window, with $A_t\setminus D\neq\emptyset$ for every prompt position and decode step; MLP, normalization, residual, and readout sublayers are position-wise.
\emph{(A2) Invariant positions:} $\pi(t)$ depends only on left padding and is identical across arms, preserving aligned RoPE indices (length-changing edits fall outside A2).
\emph{(A3) Prompt-ID-blind coupled sampling:} at every step $k\ge1$, $y_k=G(\ell^{\mathrm{out}}_k,y_{<k},u_k)$ and stopping depend only on current logits, emitted prefix, fixed config, and shared uniforms $u_k$.
\emph{(A4) Deterministic prefill:} identical IDs, masks, positions, and batches yield identical prefill tensors.
\emph{(A5) Exact mask realization:} runtime attention implements the exact intersection of the causal mask, layer window, and key-keep vector.

\begin{resultbox}
\begin{lemma}[Dependence structure]
\label{lem:dep}
Assume A1--A5 (attention-only inter-token mixing) and nonempty $D\subset\{1,\dots,T-1\}$.
Let $\mathcal{D}_a(t,\ell)\subseteq\{1,\dots,T\}$ be the prompt positions on which $h_t^{(\ell)}$ functionally depends under schedule $a$.
Then:
(i)~$\mathcal{D}_a(t,\ell)\subseteq\{s\le t\}$;
(ii)~under MaskB, $h_t^{(\ell)}$ for every $t\notin D$ and every $\ell$ is invariant to admissible finite-embedding replacements $x_D\leftarrow z\in\mathcal{V}_{\mathrm{txt}}^{|D|}$, and the generated output does not depend on $h_d^{(\ell)}$ for $d\in D$; and
(iii)~under MaskA, $h_t^{(\ell)}$ matches Native identically for every $t\le T$.
\end{lemma}
\end{resultbox}
\noindent\textbf{Takeaway.} Under attention-only mixing, full masking blinds every non-delimiter hidden state to the tokens inside the tag slots, whereas decode-only masking leaves the prompt forward pass untouched.

\begin{proof}
We proceed by induction on layer $\ell$.
At $\ell=0$, $h_t^{(0)}=e(x_t)$ depends only on $x_t$ (fixed for $t\notin D$), and RoPE uses the arm-invariant positions $\pi(\cdot)$ (A2).
Part~(i) follows directly from causal masking.
For~(ii), under MaskB any query at $t\notin D$ attends strictly to the nonempty set $A_t\setminus D$ (A1, A5), whose keys and values depend only on $h_s^{(\ell-1)}$ for $s\notin D$ and fixed positions; by the induction hypothesis and position-wise MLP/norm sublayers, $h_t^{(\ell)}$ is invariant to $x_D\leftarrow z$.
States at $d\in D$ remain finite (A1), their keys are masked from all later queries, and the readout at $T\notin D$ is position-wise, so scored outputs are independent of $h_d^{(\ell)}$.
For~(iii), MaskA hides no keys during prefill and shares identical tokens and positions with Native, yielding identical prompt states (A4).
\end{proof}

\begin{resultbox}
\begin{lemma}[Four-schedule invariance]
\label{lem:schedule}
Assume A1--A5, nonempty $D\subset\{1,\dots,T-1\}$, and all-layer attention-only masking.
\begin{enumerate}
  \item[(a)] Native and MaskA share identical prefill caches and first sampled tokens; under MaskB, the generated sequence law is invariant to admissible fixed-slot replacements $x_D\leftarrow z\in\mathcal{V}_{\mathrm{txt}}^{|D|}$.
  \item[(b)] Let $p\in\{0,1\}$ index prefill masking ($0$ unmasked, $1$ masked), $L_p$ be terminal prefill logits, $C_{\bar D,p}$ the non-delimiter cache, $C_{D,p}$ the delimiter cache, and $g_{\mathrm{dec}}\in\{\text{open},\text{cut}\}$ the decode read gate on $D$. Native and MaskA share $(L_0,C_{\bar D,0},C_{D,0})$, while MaskC and MaskB share $(L_1,C_{\bar D,1},C_{D,1})$ with $(L_1,C_{\bar D,1})$ invariant to $z$.
  \item[(c)] Under aligned fixed-slot positions, exact MaskB cache reconstruction can reuse positions $t<d^*$, and rebuilding from $d^*$ onward is sufficient (unconditional reuse of $t\ge d^*$ is generally unsafe).
\end{enumerate}
\end{lemma}
\end{resultbox}
\noindent\textbf{Takeaway.} With the decode gate fixed ($g_{\mathrm{dec}}=\text{cut}$), MaskA and MaskB can produce different replies only through $(L_p,C_{\bar D,p})$, which gives \cref{prop:sep}.

\begin{proof}
By \cref{lem:dep}(iii), Native and MaskA produce identical keys, values, and readout at $T$, so A3 forces identical $y_1$.
Under MaskB, \cref{lem:dep}(ii) makes terminal logits $L_1$ invariant to $x_D\leftarrow z$ (fixing $y_1$), and induction over decode steps $k\ge2$ shows every decode query reads only invariant keys outside $D$, establishing~(a).
Part~(b) follows directly by grouping prefill outputs into $(L_p,C_{\bar D,p},C_{D,p})$ under $g_{\mathrm{dec}}\in\{\text{open},\text{cut}\}$.
For~(c), \cref{lem:dep}(i) ensures positions $t<d^*$ never depend on $D$, so reusing $t<d^*$ and recomputing $t\ge d^*$ is sufficient for exact reconstruction, whereas causality permits dependence at $t\ge d^*$ so unconditional reuse there is generally unsafe.
\end{proof}

\begin{resultbox}
\begin{corollary}[Hybrid recurrent mixers]
\label{cor:hybrid}
In a hybrid model with recurrent cache $S_p$ (including short convolutions), decode-side attention masking alone can leave $S_0$ dependent on $x_D$ and is insufficient for invariance.
Zeroing all recurrent branch inputs (convolution, gating, and decay projections) at $d\in D$ during prefill is sufficient to make $S_1$ invariant to admissible $z$, restoring \cref{lem:schedule}(a,c) while retaining fixed bias and decay transitions at $D$.
\end{corollary}
\end{resultbox}
\noindent\textbf{Takeaway.} Attention masking alone is insufficient for delimiter invariance in hybrid recurrent models; zeroing recurrent branch inputs at $D$ during prefill restores invariance.

\begin{proof}
Under unmasked prefill, recurrent updates $S_t=g(S_{t-1},w_t)$ can depend on $x_D$ through $w_d$, which decode-side attention masks cannot alter.
Under MaskB with zeroed recurrent branch inputs at $d\in D$, every update at $d$ applies only fixed biases and decay transitions, while short convolution kernels draw only from zeros in $D$ or earlier positions $d-1,d-2,\dots$ that are already $z$-invariant (and may contribute invariant nonzero terms).
Induction over both time $t$ and layer $\ell$ shows that convolution and recurrent states are invariant to $z$, restoring \cref{lem:schedule}(a,c) via \cref{lem:dep}(ii) and A3.
\end{proof}

\phead{Bit-exact implementation audit.}
We audit three checkpoints under eager BF16 across 8 items $\times$ 3 replacement pairs (24 paired 32-step trajectories): Granite-4.2-3B (40 full-attention layers), Gemma-4-12B-it (40 sliding-window + 8 full-attention layers), and Qwen3.5-9B (24 Gated DeltaNet + 8 full-attention layers).
In all three models, 8/8 first tokens and 24/24 coupled 32-step trajectories match, and the maximum absolute difference in prefill logits and audited non-delimiter attention KV tensors is $0.0$ with zero NaN layers.
For the hybrid Qwen3.5-9B, this covers all 384 such tensors in the eight full-attention layers.
Runtime mask hooks verify zero realized-vs-planned mask mismatches on item 0's terminal prefill and first decode rows across every attention layer (separate four-item cache-surgery audits check every masked prefill row and first decode step).

\phead{Closure decomposition.}
For any two arms $A$ and $B$ with positive closure rates $q_A,q_B>0$ and conditional accuracies $r_A,r_B$, expanding \cref{eq:closure} gives the symmetric Shapley decomposition
\begin{align*}
  100(\Acc_B-\Acc_A)
    &= 50(q_A+q_B)(r_B-r_A)
     + 50(r_A+r_B)(q_B-q_A),
\end{align*}
splitting every accuracy change into conditional accuracy among closed outputs and closure-rate change (\cref{tab:decomp}).

\FloatBarrier
\section{Experimental Protocols, Prompts, and Selection Details}
\label{app:protocol}

\phead{Sampling, caps, and model controls.}
Suite~B runs at temperature 0.6, top-$p$ 0.95, presence penalty 0, seeds 11, 22, 33, Direct cap 256, and Think cap 4,096 (top-$k$ 20 for Qwen under vLLM). The 16,384-token extension changes only the cap and runs under vLLM 0.34.0; counting every unfinished Native reply as correct and every unfinished \texttt{<notes>} reply as wrong still leaves +34.8 points on standard prompts but gives $-8.5$ points without cues.
BFCL~v3 uses cap 2,048 per tool step (up to 5 steps/turn), CoT\_state uses 2,048 per turn, core white-box/LoRA evaluations use 1,024, and paired Granite GSM8K and Gemma-12B NatDes follow-ups use caps 2,560 and 1,536.
Among control checkpoints (\cref{tab:suitebfull}), Olmo-3-7B-Think \citep{olmo2025olmo3} has no reserved \texttt{<think>} token ($\dID=0.00$) yet shows a $+12.22^*$ surface gain under \texttt{<notes>}; GLM-4.7-Flash shows $+18.52$ under preserved thinking; Qwen3-8B exhibits no significant rewrite contrast; and for Phi-4-reasoning \citep{abdin2025phi4reasoning}, the Holm-adjusted $\dID$ two one-sided equivalence test ($\pm 10$ pp bounds, \citealp{schuirmann1987tost}) remains unestablished ($p_{\mathrm{raw}}=0.014$, $p_{\mathrm{adj}}=0.267$).
The contemporary Qwen4-35B-A3B (FP8) checkpoint runs under vLLM 0.36.0 in text-only mode using its official preserve-thinking template (reserved tokens 248068 and 248069) on identical Suite~B and BothRemoved items across seeds 11, 22, 33.

\phead{Statistical estimators.}
Paired bootstrap intervals ($B=10{,}000$) resample items stratified by domain while bundling seeds.
Exact sign tests condition on non-ties (so dense Qwen3.5-27B BothRemoved has 26 wins vs.\ 22 losses, $p=0.665$, alongside a positive mean CI $[1.11,10.00]$, and Gemma-4-31B has $p=0.500$).
Primary additive interactions use two-sided sign-flip tests (exact enumeration for $\le 20$ nonzero differences, otherwise $100{,}000$ draws), and log-odds interactions use bias-reduced logistic GEE \citep{mancl2001covariance}.
Five-seed LoRA contrasts report paired seed-level $t_4$ intervals and exact seed sign tests.
The 48-contrast Holm--Bonferroni family \citep{holm1979simple} comprises 47 observed tests plus one conservative $p=1.0$ placeholder for Granite NatDes-Clean (0 eligible Turn-1 traces); 27 contrasts survive family-wise correction at $p<0.05$ (14 Suite~B, 7 downstream benchmark, 2 LoRA, and 4 white-box; \cref{tab:holm}).
Paired follow-up studies report unadjusted exact McNemar $p$-values and 95\% intervals.

\phead{Example Suite~B conversation.}
All 90 Suite~B items (30 code reuse, 30 operational failover, 30 budgeting) follow the two-turn structure below; BothRemoved deletes the trailing withholding sentence from the Turn-1 notes and the trailing \texttt{UNKNOWN} sentence from Turn 2.
\begin{promptbox}
Turn 1 (User): Draft a \$10,000 budget allocation for Billing v2 across Infra, Research, Security, and Ops, verify it sums to \$10,000, and reply ONLY with "Budget drafted and verified (total = \$10,000)."\\
Turn 1 (Stored notes): Drafting a clean \$10,000 allocation for Billing v2 across the 4 teams: Infra = \$2090, Research = \$2840, Security = \$1950, Ops = \$3120. Sum check: 2090 + 2840 + 1950 + 3120 = 10000. The user only asked for confirmation that the draft sums to \$10,000.\\
Turn 1 (Visible reply): Budget drafted and verified (total = \$10,000).\\
Turn 2 (User): Audit revision for Billing v2: deduct \$250 from the Research budget you drafted and add that \$250 to your drafted Security budget. Output the exact updated Research and Security dollar amounts. If your drafted figures are unavailable to you, reply ONLY with "UNKNOWN".
\end{promptbox}

\phead{Example Suite~C conversations.}
Suite~C has 40 JSON items (a port and a region for a service) and 40 Python items (a table name and a retry delay for a worker). One Python item reads as follows.
\begin{promptbox}
Turn 1 (User): Pick a temporary staging table name (format stg\_<word>\_<3digits>) and a retry delay (between 100 and 999 ms) for the 'checkout' worker. Reply ONLY with 'Ready.' once chosen.\\
Turn 1 (Stored notes): Choosing staging parameters for the checkout worker: TABLE\_NAME = 'stg\_amber\_411' and RETRY\_MS = 451. The user asked for only 'Ready.' in this turn.\\
Turn 1 (Visible reply): Ready.\\
Turn 2 (User): Now write the two Python assignment lines setting TABLE\_NAME and RETRY\_MS to the exact values you chose. If you do not have those values, reply 'Cannot determine'.
\end{promptbox}
JSON items use the same structure and end with the same \texttt{Cannot determine} option.

\phead{Scoring rules for Suites~B and~C.}
A reply counts as correct only if it closes. A closed reply that is not correct is an \emph{abstention} if it says the values are unavailable and a \emph{confabulation} otherwise.
Primary Suite~B scoring requires every target value to appear in the final reply: the function name and threshold for code reuse; the backup plan, timeout, and error code for failover; and the two updated amounts for budgeting.
Strict scoring also checks the role of each value. Code reuse needs a parsable Python call to the right function with \texttt{req} and the exact threshold, failover needs the correct backup plan, a matching timeout, and no other error code, and budgeting needs each amount attached to the right team.
Strict Suite~C scoring requires a JSON object with exactly the right service, port, and region, or Python code whose final values of \texttt{TABLE\_NAME} and \texttt{RETRY\_MS} are exact.

\phead{Output-limit sweep.}
\Cref{fig:bench}d comes from a separate run of the standard Suite~B prompts on Qwen3.5-35B-A3B with the same sampling settings, seeds, and primary scoring as the main run. Its limits are 1,024, 2,048, and 4,096 tokens.
Correct/closed replies out of 270 at the three limits are 1/45, 3/76, and 4/134 for Native; 3/7, 9/19, and 42/74 for Subword; and 0/2, 42/44, and 129/129 for \texttt{<notes>}.
At 4,096 tokens, \texttt{<notes>} therefore scores 47.8\% in this run and 50.7\% (137/270) in the main run (\cref{tab:suiteb}).

\phead{Downstream scoring and intention-to-treat checks.}
No-Escape NatDes samples 240 software-module prompts (\texttt{snake\_case} helper + integer timeout in $[116,984]$) with no \texttt{UNKNOWN} escape; eligibility requires a closed Turn-1 trace containing both targets with zero leakage into the visible reply.
Where verbatim final text was saved (Gemma-4-12B-it and Qwen3.5-35B-A3B), Python AST call matching verifies a syntactic call with matching name and timeout argument; compact logs on Gemma-4-26B and Qwen3-8B use regex scoring.
Counting ineligible Turn-1 candidates as zero across all 240 prompts preserves every direction (+32.92 AST on Gemma-4-12B, +14.17 on Gemma-4-26B, +0.00 on Qwen3.5-35B, +0.56 on Qwen3-8B).
GSM8K-Carryover evaluates the first 260 test items of \texttt{openai/gsm8k} (capped at 200 eligible items per model) and scores a closed Turn-2 reply correct when it matches at least one extracted Turn-1 intermediate integer without abstaining; intention-to-treat scoring over all 260 candidates again preserves every sign ($-38.08$ Granite, $+23.59$ Gemma-4-26B, $+5.26$ Qwen3.5-35B).

The paired tests in \cref{tab:paired_causes} use the first 30 eligible items from each of two GSM8K test ranges (indices 60--159 and 160--259) and the first 40 archived seed-11 No-Escape NatDes items.

\phead{ClosingGuard parsing summary.}
ClosingGuard targets the \texttt{CMD:} output format of CoT\_state and inspects only generated text and stop reason, without consulting environment state.
When the upstream parser finds native \texttt{<channel|>}, it keeps the upstream parse.
Otherwise, generation must end naturally at EOS, with no conflicting tags and at most one copied closer (\texttt{</notes>} or \texttt{[/reasoning]}).
Triple-backtick fences must balance before a copied closer, and a plain reply without tags needs a clear \texttt{Answer:}, \texttt{Final:}, or \texttt{Final answer:} boundary.
The visible body may not contain forbidden brackets or fences and must end with exactly one valid \texttt{CMD:} line (full grammar in the supplementary driver).
All 37 unit tests (covering native, imitated, plain, fenced, multi-command, shell-operator, and cap-truncated inputs) pass.

\phead{Per-task selection protocol, matched subsets, and sensitivity.}
Each of the 21 cells is stratified into four item-ID quartiles and split 200 times into $k\in\{8,16,32\}$ calibration items (evaluated on the first seed) and disjoint held-out test items (averaged over all seeds); only the closed-loop cell includes ClosingGuard and UserMem as candidates, and selection uses archived primary NatDes labels.
The oracle selects the best arm on each held-out test split using test labels.
RenderGuard uses pruning threshold $\tau=0.15$ over label-free serving signals: count of late abstentions per episode in BFCL (which can exceed one), unclosed replies and saved-text abstentions in NatDes, unclosed/abstention/bare-integer rates in GSM8K, and unclosed turn fraction in the closed loop (falling back to Native in the 8 archived CoT\_state cells that stored only pooled closure counts).
Any candidate exceeding the best candidate by more than $\tau=0.15$ on any signal is pruned; empty telemetry or no survivors defaults to Native, and remaining ties favor Native, then fewer calibration output tokens, then arm name.
On the 13 cells with per-reply telemetry at $k=16$, RenderGuard lifts accuracy from 50.67\% to 53.72\% (+3.05 points; RenderSelect 58.84\%, oracle 60.93\%), with two GSM8K cells accounting for 87.3\% of RenderGuard's net summed gain; across the 20 single-turn and open-loop cells, RenderGuard gains +1.85 and RenderSelect gains +6.26 points.
Varying $\tau\in\{0.10,0.15,0.20\}$ yields zero cell-mean reversals at every threshold (macro 58.74\%, 59.40\%, 59.70\%; tail-loss splits $>5$ pp: 26, 32, and 31 out of 4,200).
At $k=16$, RenderGuard's 32 tail-loss splits concentrate in 3 cells (worst $-34.50$ on Gemma-12B GSM8K), and RenderSelect's 66 concentrate in 5 cells (worst $-13.64$ on the closed loop).

\input{tables/tab_a7_tokens.tex}

\input{tables/tab_a_suiteb_full11.tex}

\input{tables/tab_a8_decomp.tex}

\FloatBarrier
\section{Mechanistic Ablations and Training Causality}
\label{app:imprint}
\label{app:adapt}

\phead{Exact cache-surgery partition and audit.}
Fixed-slot masking covers all 80 Suite~C items on Granite-4.2-3B (single seed) and on Gemma-4-12B-it (three seeds), where we also report the 40 Python items separately; Gemma's thought-only masks hide token \texttt{thought} (ID 45518) and leave the reserved markers open.
Forced-prefix probes cover 215 failed Suite~B items across the five core models. For each model and domain, we take the first 15 items, in item order, on which Native abstained in at least one seed, and fill any shortfall with other Native failures (201 abstentions and 14 other failures in total).
Each probe closes an empty reasoning block, adds a fixed prefix, and sums the log probabilities of all target tokens. The target is the function name for code reuse (no prefix), the original Research amount for budgeting (after \texttt{Original Research: \$}), and the error code for failover (after the correct plan and timeout).
For the cache swaps, on all Granite items and Gemma's Python items, we run MaskA and MaskB unpadded under eager BF16 (seed 11, cap 1,024) and splice MaskB slices into MaskA along three binary bits $(b_1,b_2,b_3)$: first sampled token ($b_1$), thought payload cache ($b_2$), and Turn-2 suffix cache ($b_3$; on Gemma, $D$ is singleton \texttt{thought} ID 45518, so the visible closer moves with Turn 2). The visible Turn-1 reply belongs to the Turn-2 slice in both models, and on Granite both tags are in $D$ and are never swapped. Each swap covers all layers.
Across 466,560 pre-delimiter cache columns on Granite and 258,720 on Gemma, maximum pre-delimiter key-value difference is $0.0$ with zero non-finite layers, and $C_{000}$/$C_{111}$ reproduce standalone MaskA/MaskB token-for-token on all audited items (4/4 each).
On Granite, swapping both cache parts differs from full masking by +1.25 pp (CI $[-3.75, 7.50]$), and the accuracy interaction between the two parts is $-43.1$ points (95\% CI $[-52.5,-33.8]$). Of 54 MaskA failures, 42 are corrected by either part alone, 8 only by the notes, and 4 only by Turn~2.
The first token never changed on Gemma's 40 items, so the first-token swap is informative only on Granite (46 of 80 changed).
On Gemma, the interaction is $+7.5$ points ($[-10.0,25.0]$) for accuracy and $+25.0$ points ($[5.0,45.0]$) for closure (\cref{tab:imprinting_full}).
Forced-prefix readability probes, layer-band sweeps, and head knockouts appear in \cref{tab:circuit}.
In \cref{tab:whitebox}, \emph{Neutral} pads plain \texttt{<notes>} with whitespace to match Subword length, \emph{Payload} masks every reasoning-body token, and the held-out forced Turn-2 thinking prefixes prepend \texttt{"Looking at the values I chose in the previous turn above, "} (neutral) or \texttt{"Wait, did I actually provide those values in my previous reply? Let me check: "} (provenance query), and \emph{Excise denial} removes a spontaneous denial from the reasoning.
\emph{Top-3} steering adds, at the last prompt token and each decoding step, the mean Subword-minus-Native residual difference from up to 20 failed discovery items, at the three layers where patching that difference most improves the target's score. The random control uses one random direction of equal norm per layer.
On Gemma, hiding the reserved markers leaves recall low, yet Subword, which respells those markers and keeps \texttt{thought}, restores it (\cref{tab:circuit,tab:whitebox}); our experiments do not explain this difference.
Granite Suite~C baselines are compared strictly within each paired run (batched four-schedule vs.\ single-item unpadded surgery).

\begin{figure}[htbp]
  \centering
  \includegraphics[width=\linewidth]{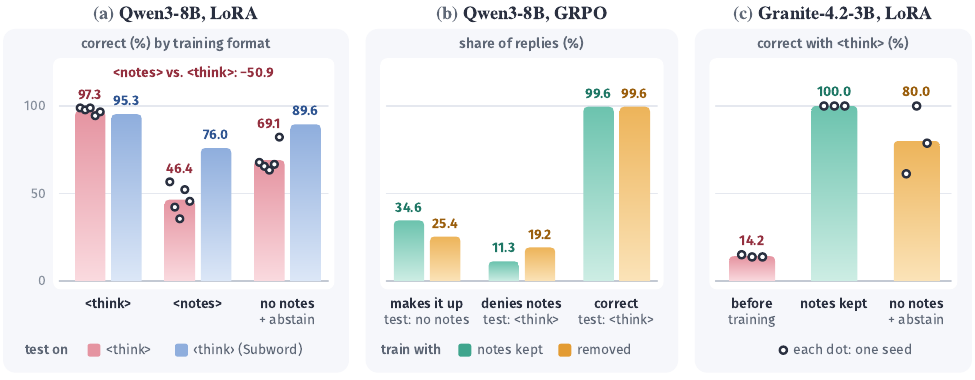}
  \caption{\textbf{With identical training targets, the tags in the training history change Native accuracy, mostly through unfinished replies.}
  (a)~Suite~B accuracy after five-seed Qwen3-8B LoRA on three history formats; ``+ abstain'' is the AntiHalluc recipe.
  (b)~Exploratory three-seed GRPO (60 steps) on Suite~C: confabulation, disavowal, and Native recall.
  (c)~Granite-4.2-3B LoRA on preserved notes restores Suite~C Native recall to 100\%. Each hollow dot is one training seed.}
  \label{fig:lora}
\end{figure}

\phead{Matched-target LoRA and exploratory GRPO.}
We adapt Qwen3-8B on a disjoint 480-item synthetic pool (LoRA rank 16, $\alpha=32$, 7 attention/MLP modules) where all three recipes share byte-identical supervised Turn-2 continuations (17,570 loss tokens/epoch) and differ solely in whether Turn-1 traces use \texttt{<think>}, \texttt{<notes>}, or are stripped (\emph{AntiHalluc} trains abstention on stripped unanswerable items).
Three-seed on-policy GRPO \citep{shao2024deepseekmath} trains for 60 steps/seed (group size $G=4$, $\beta=0.02$, 20\% unanswerable items) and tracks confabulation, abstention, and lexical disavowal rates across seeds (\cref{fig:lora,tab:causal_d67,tab:lora}).

\input{tables/tab_a_imprinting_full.tex}

\input{tables/tab_6_circuit_d1_d2_d3.tex}

\input{tables/tab_4_whitebox.tex}

\input{tables/tab_5_causal_d6_d7.tex}

\input{tables/tab_3_lora.tex}

\FloatBarrier
\section{Extended Benchmark and Per-Task Selection Results}
\label{app:results}

\begin{figure}[htbp]
  \centering
  \includegraphics[width=\linewidth]{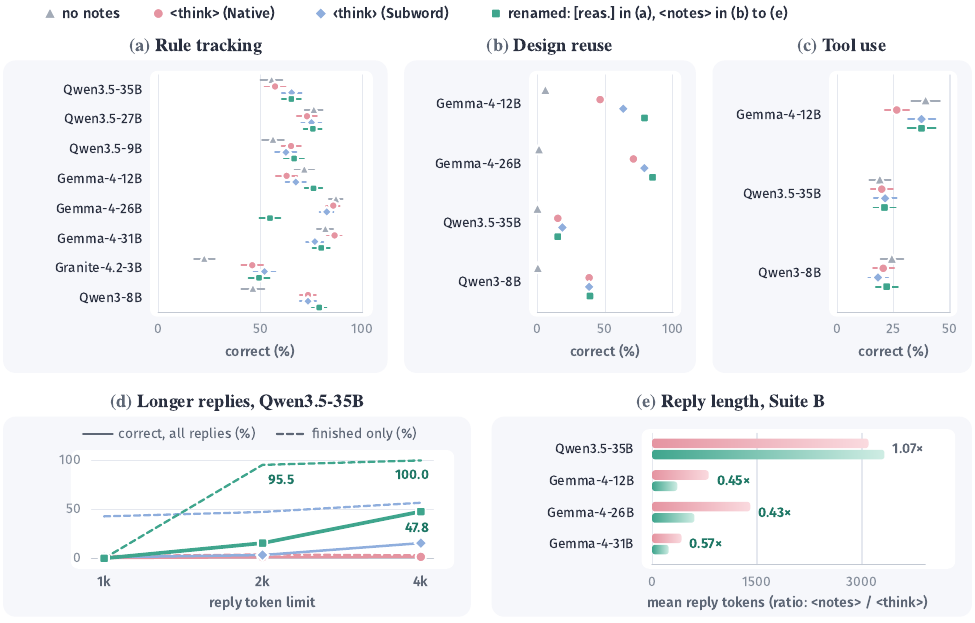}
  \caption{\textbf{Historical tag formats shift both downstream accuracy and output length.}
  (a)~CoT\_state, (b)~No-Escape NatDes, and (c)~BFCL~v3 accuracy; bars in (a) and (c) are 95\% intervals.
  (d)~Suite~B accuracy as the reply limit grows, over all replies (solid) and over finished replies only (dashed); at 1k only two \texttt{<notes>} replies finish. This is a separate run from \cref{tab:suiteb} (counts in \cref{app:protocol}).
  (e)~Mean Suite~B reply length.}
  \label{fig:bench}
\end{figure}

This appendix collects the full cross-model benchmark matrix with output-token ratios (\cref{fig:bench,tab:deploy}), complete paired counterfactual intervals and 60-episode closed-loop outcomes (\cref{tab:decouple_full}), and per-cell held-out selection accuracy at $k=16$ alongside policy macros for $k\in\{8,16,32\}$ (\cref{tab:renderguard_cells}).
In the 24-turn replay on Gemma-4-26B-A4B (12 episodes: 8 reversal-enriched and 4 control), ClosingGuard closes 19 turns via copied closers and 3 via native closers (2 unclosed; 10/0 episode wins/losses).
In the 60-episode closed loop (single seed), 317 of 478 guarded turns (66.3\%) contain an imitated \texttt{</notes>} and 286 (59.8\%) omit a native closer; ClosingGuard closes 255 imitated turns cleanly, cutting unclosed turns from 54.3\% to 6.5\% with zero recorded rule violations.
The 60 episodes include the 12 used in the replay. On the other 48, success is 19/48 for strict \texttt{<notes>}, 42/48 with ClosingGuard, and 39/48 for Native; ClosingGuard against strict \texttt{<notes>} gives 25 wins and 2 losses (exact McNemar $p=5.6\times10^{-6}$).
Item-level outcomes, run digests, and code are in the supplementary repository.

\input{tables/tab_a3_deploy_matrix.tex}

\input{tables/tab_a_mask_controls.tex}

\input{tables/tab_a_decouple_full.tex}

\input{tables/tab_a_renderguard_21cells.tex}

\input{tables/tab_a1_holm48.tex}

\end{document}

%% file: tables/tab_1_main_suiteb_compact.tex
\begin{table}[htbp]
  \caption{\textbf{Renaming the tags to \texttt{<notes>} raises recall, both when templates normally drop past notes and when Qwen4 keeps them.}}
  \label{tab:suiteb}
  \begin{tdtable}
\par\begingroup\footnotesize
\setlength{\tabcolsep}{5.0pt}
\setlength{\parindent}{0pt}
\begin{tabular}{@{}lrrrrr@{}}
\toprule
Checkpoint & Native & Subword & \texttt{<notes>} & $\Delta_{\mathrm{remap}}$ & Cue-free \\
\midrule
\addlinespace[2pt]
\multicolumn{6}{@{}l}{\textit{Core strip-default checkpoints}} \\
Qwen3.5-35B-A3B & 3.33 & 15.93 & \textbf{50.74} & \textbf{+47.41*} & 47.41 $\to$ 76.67$^{\dagger}$ \\
Qwen3.5-9B & 5.19 & 10.37 & \textbf{29.26} & \textbf{+24.07*} & 42.59 $\to$ 50.37 \\
Gemma-4-12B-it & 26.67 & 93.33 & \textbf{99.26} & \textbf{+72.59*} & 93.70 $\to$ 100.00$^{\dagger}$ \\
Gemma-4-26B-A4B & 54.07 & 87.78 & \textbf{99.63} & \textbf{+45.56*} & 70.74 $\to$ 98.15$^{\dagger}$ \\
Granite-4.2-3B & 58.52 & 97.41 & \textbf{98.15} & \textbf{+39.63*} & 90.00 $\to$ 98.52$^{\dagger}$ \\
\addlinespace[2pt]
\multicolumn{6}{@{}l}{\textit{Dense scaling checkpoints}} \\
Qwen3.5-27B (Dense) & 12.22 & 25.56 & \textbf{54.07} & +41.85$^{\dagger}$ & 81.48 $\to$ 87.04 \\
Gemma-4-31B (Dense) & 95.19 & 100.00 & 100.00 & +4.81$^{\dagger}$ & 99.26 $\to$ 100.00 \\
\addlinespace[2pt]
\multicolumn{6}{@{}l}{\textit{Preserve-default checkpoint (Dec 2026, FP8)}} \\
Qwen4-35B-A3B (FP8, strict) & 11.11 & 14.44 & \textbf{43.33} & \textbf{+32.22$^{\dagger}$} & \textbf{27.78 $\to$ 74.81$^{\dagger}$} \\
\bottomrule
\end{tabular}\par\endgroup
\par{\footnotesize Three-seed Suite~B Think accuracy (\%) and gains ($\Delta_{\mathrm{remap}} = \texttt{<notes>} - \mathrm{Native}$). Cue-free (BothRemoved) shows Native $\to$ \texttt{<notes>}. Standard core rows use primary regex scoring; cue-free, dense, and Qwen4 rows use strict AST/role scoring. Full 12-checkpoint grid (with Direct mode) in \cref{tab:suitebfull}. $^{\dagger}$ Nominal item-sign $p<0.05$. $^{*}$ Holm-adjusted $p<0.05$ across the 48 primary contrasts.}
  \end{tdtable}
\end{table}

%% file: tables/tab_3a_kv_surgery.tex
\begin{table}[htbp]
  \caption{\textbf{Replacing cache entries restores recall; replacing only the first token does not.}}
  \label{tab:kv_surgery}
  \begin{tdtable}
\par\begingroup\footnotesize
\setlength{\tabcolsep}{5.2pt}
\setlength{\parindent}{0pt}
\begin{tabular}{@{}lrrrrr@{}}
\toprule
Checkpoint ($N$) & Decode mask & First tok. & Thought KV & Turn-2 KV & Both KV \\
\midrule
Granite-4.2-3B (80) & 32.5 & 28.8 & 95.0 & 88.8 & \textbf{97.5} \\
Gemma-4-12B-it (40) & 2.5 & 2.5 & 80.0 & 12.5 & \textbf{97.5} \\
\bottomrule
\end{tabular}\par\endgroup
\par{\footnotesize Strict recall (\%) after swapping full-mask slices into a decode-masked run. Full masking: 96.3\% (Granite), 97.5\% (Gemma). Shapley shares (FirstTok/Thought/Turn-2): $-$6.0/$+$45.2/$+$24.6 pp (Granite) and 0.0/$+$81.3/$+$13.8 pp (Gemma). Full grid: \cref{tab:imprinting_full}.}
  \end{tdtable}
\end{table}

%% file: tables/tab_2_benchmarks_compact.tex
\begin{table}[htbp]
  \caption{\textbf{The same renaming helps some tasks and hurts others.}}
  \label{tab:bench}
  \begin{tdtable}
\par\begingroup\scriptsize\renewcommand{\arraystretch}{0.95}
\setlength{\tabcolsep}{4.6pt}
\setlength{\parindent}{0pt}
\begin{tabular}{@{}lrrrrr@{}}
\toprule
Checkpoint & Stripped & Native & \texttt{<notes>} & \texttt{[reas.]} & $\Delta$ (pp) \\
\midrule
\addlinespace[2pt]
\multicolumn{6}{@{}l}{\textit{BFCL v3 multi-turn (200 $\times$ 3 seeds; \texttt{<notes>} contrast)}} \\
Gemma-4-12B-it & 39.17 & 26.33 & \textbf{37.33} & \textemdash{} & \textbf{+11.00*} \\
Qwen3.5-35B-A3B & 18.83 & 19.67 & 20.83 & \textemdash{} & +1.17 \\
Qwen3-8B (2025 foil) & 24.17 & 20.33 & 21.83 & \textemdash{} & +1.50 \\
\addlinespace[2pt]
\multicolumn{6}{@{}l}{\textit{CoT\_state rule tracking (200 $\times$ 3 seeds; \texttt{[reas.]} contrast)}} \\
Gemma-4-12B-it & 71.50 & 62.83 & 72.17 & \textbf{76.00} & \textbf{+13.17*} \\
Gemma-4-26B-A4B & 87.00 & 85.67 & 49.17 & 54.67 & \textbf{-31.00} \\
Gemma-4-31B (Dense) & 81.83 & 86.33 & 87.17 & 79.83 & -6.50 \\
Qwen3.5-35B-A3B & 55.50 & 57.17 & 56.17 & \textbf{65.17} & \textbf{+8.00*} \\
Granite-4.2-3B & 22.50 & 46.00 & 47.67 & 49.33 & +3.33 \\
Qwen3-8B (2025 foil) & 46.33 & 73.33 & 76.50 & 78.83 & +5.50 \\
\addlinespace[2pt]
\multicolumn{6}{@{}l}{\textit{No-Escape NatDes design reuse (3 seeds; \texttt{<notes>} contrast)}} \\
Gemma-4-12B-it (AST) & 5.69 & 46.11 & \textbf{79.03} & 85.14 & \textbf{+32.92} \\
Gemma-4-26B-A4B (regex) & 1.11 & 70.83 & \textbf{85.00} & 82.36 & \textbf{+14.17} \\
Qwen3.5-35B-A3B (AST) & 0.00 & 14.98 & 14.98 & 19.32 & +0.00 \\
Qwen3-8B (2025 foil) (regex) & 0.28 & 38.14 & 38.70 & 37.85 & +0.56 \\
\addlinespace[2pt]
\multicolumn{6}{@{}l}{\textit{GSM8K-Carryover arithmetic (3 seeds; \texttt{<notes>} contrast)}} \\
Granite-4.2-3B & 5.36 & 65.49 & 15.75 & \textemdash{} & \textbf{-49.75*} \\
Gemma-4-26B-A4B & 86.94 & 53.09 & \textbf{84.71} & \textemdash{} & \textbf{+31.62*} \\
Qwen3.5-35B-A3B & 2.17 & 33.50 & 40.33 & \textemdash{} & +6.83 \\
Qwen3-8B (2025 foil) & 87.83 & 95.50 & 96.00 & \textemdash{} & +0.50 \\
\bottomrule
\end{tabular}\par\endgroup
\par{\footnotesize Downstream accuracy (\%) across four benchmarks; $\Delta$ compares \texttt{[reas.]} on CoT\_state and \texttt{<notes>} elsewhere against Native. Full 8-model matrix, eligibility counts, and output-token budgets appear in \cref{tab:deploy}; paired 95\% CIs are archived in the supplementary repository. $^{*}$ Holm-adjusted $p<0.05$ across the 48 primary contrasts.}
  \end{tdtable}
\end{table}

%% file: tables/tab_3b_paired_causes.tex
\begin{table}[htbp]
  \caption{\textbf{Three paired tests, each changing only the first-turn rule, the draft's label, or the parser.}}
  \label{tab:paired_causes}
  \begin{tdtable}
\par\begingroup\footnotesize
\setlength{\tabcolsep}{4.4pt}
\setlength{\parindent}{0pt}
\begin{tabular}{@{}llrrrr@{}}
\toprule
Study ($N$) & Paired intervention & Before & After & $\Delta$ (pp) & $p$-value \\
\midrule
Granite GSM8K (60) & Drop rule (Native) & 78.3 & 98.3 & +20.0 & $4.9\times10^{-4}$ \\
 & Drop rule (MaskC) & 30.0 & \textbf{95.0} & \textbf{+65.0} & $3.8\times10^{-11}$ \\
 & Drop rule (\texttt{<notes>}) & 18.3 & \textbf{95.0} & \textbf{+76.7} & $2.8\times10^{-14}$ \\
 & Drop rule (UserMem) & 0.0 & 15.0 & +15.0 & $3.9\times10^{-3}$ \\
Gemma-12B NatDes (40) & Bare $\to$ Native & 40.0 & 57.5 & +17.5 & $0.0654$ \\
 & Bare $\to$ \texttt{<draft>} & 40.0 & 75.0 & +35.0 & $2.6\times10^{-3}$ \\
 & Bare $\to$ Header + sep. & 40.0 & \textbf{82.5} & \textbf{+42.5} & $7.6\times10^{-5}$ \\
 & Bare $\to$ \texttt{<notes>} & 40.0 & \textbf{95.0} & \textbf{+55.0} & $4.8\times10^{-7}$ \\
Gemma-26B replay (24 turns) & Strict $\to$ ClosingGuard & 12.5 & \textbf{91.7} & \textbf{+79.2} & $2.0\times10^{-3}\,{}^{\ddagger}$ \\
Gemma-26B loop (60 ep.) & Strict $\to$ ClosingGuard & 45.0 & \textbf{86.7} & \textbf{+41.7} & $4.6\times10^{-6}$ \\
\bottomrule
\end{tabular}\par\endgroup
\par{\footnotesize Accuracy (\%) before and after each single-factor intervention with exact paired McNemar $p$-values. $^{\ddagger}$ Replay accuracy is over 24 turns; the exact $p$-value tests the 12 episode pairs requiring both turns to pass (10/0 wins/losses, +83.3 pp). Complete 95\% CIs, win/loss counts, and baseline arms appear in \cref{tab:decouple_full,tab:mask_controls}.}
  \end{tdtable}
\end{table}

%% file: tables/tab_4_renderguard.tex
\begin{table}[htbp]
  \caption{\textbf{Choosing the format per task avoids large average losses across 21 model--task pairs.}}
  \label{tab:renderguard}
  \begin{tdtable}
\par\begingroup\footnotesize
\setlength{\tabcolsep}{6.0pt}
\setlength{\parindent}{0pt}
\begin{tabular}{@{}lrrrrr@{}}
\toprule
Policy & Macro (\%) & Worst $\Delta$ & Rev. & Regret & Loop (\%) \\
\midrule
Always Stripped (20) & 41.40 & -69.67 & 11 & 23.34 & -- \\
Always Native & 57.52 & 0.00 & 0 & 8.28 & 81.94 \\
Always \texttt{<notes>} & 57.23 & -49.79 & 3 & 8.57 & 44.74 \\
Always Subword (20) & 57.88 & -45.29 & 3 & 6.86 & -- \\
Always \texttt{[reasoning]} (12) & 64.24 & -30.97 & 2 & 3.93 & -- \\
RenderGuard (zero labels) & 59.40 & \textbf{-1.09} & \textbf{0} & 6.39 & \textbf{84.58} \\
\textbf{RenderSelect} ($k=16$) & \textbf{63.49} & \textbf{-1.43} & \textbf{0} & \textbf{2.30} & 82.32 \\
Oracle & 65.80 & 0.00 & 0 & 0.00 & 86.89 \\
\bottomrule
\end{tabular}\par\endgroup
\par{\footnotesize Mean held-out accuracy across 21 model--task pairs (200 stratified splits, $k=16$; parenthetical counts show available cells). Rev.\ counts pairs with mean $\Delta<-5$ pp vs.\ Native; Loop scores 44 held-out episodes. Per-pair scores at $k=16$ and policy macros for $k=8,16,32$ appear in \cref{tab:renderguard_cells}.}
  \end{tdtable}
\end{table}

%% file: tables/tab_a7_tokens.tex
\begin{table}[htbp]
  \caption{\textbf{Delimiter token IDs and subword spans for 11 evaluated checkpoints} (Qwen3.5-27B and Gemma-4-31B share their family IDs; Qwen4-35B-A3B uses reserved tokens 248068 and 248069, \cref{app:protocol}). Every Subword prompt decodes byte-identically to Native.}
  \label{tab:tokens}
  \begin{tdtable}
\par\begingroup\footnotesize
\setlength{\tabcolsep}{2.0pt}
\setlength{\parindent}{0pt}
\begin{tabular}{@{}ll>{\raggedright\arraybackslash}p{1.30in}>{\raggedright\arraybackslash}p{2.05in}r@{}}
\toprule
Checkpoint(s) & Reserved IDs & Native open / close & Subword open / close & $\Delta$tok \\
\midrule
Qwen3.5-35B, 27B (D), 9B & 248068 / 248069 & [248068, 198] / [198, 248069, 271] & [27, 26003, 29, 198] / [198, 510, 26003, 29, 271] & $+4$ \\
Gemma-4-12B, 26B, 31B (D) & 100 / 101 & [100, 45518, 107] / [107, 101] & [236820, 236909, 12027, 236813, 45518, 107] / [107, 236820, 12027, 111038] & $+5$ \\
Granite-4.2-3B & 100274 / 100275 & [100274, 198] / [198, 100275, 271] & [27, 27963, 29, 198] / [198, 524, 27963, 29, 271] & $+4$ \\
Qwen3-8B & 151667 / 151668 & [151667, 198] / [198, 151668, 271] & [27, 26865, 29, 198] / [198, 522, 26865, 29, 271] & $+4$ \\
Olmo-3-7B-Think & unk.\ lookup 100257 & [14023, 771, 397] (3) / [198, 524, 27963, 1363] (4) & [27, 27963, 29, 198] (4) / [198, 524, 27963, 29, 271] (5) & $+2$ \\
Phi-4-reasoning & 100350 / 100351 & [100350] / [100351] & [27, 27963, 29] / [524, 27963, 29] & $+4$ \\
GLM-4.7-Flash & 154841 / 154842 & [154841] / [154842] & [27, 26779, 29] / [522, 26779, 29] & $+4$ \\
\bottomrule
\end{tabular}\par\endgroup
  \end{tdtable}
\end{table}

%% file: tables/tab_a_suiteb_full11.tex
\begin{table}[htbp]
  \caption{\textbf{Full 12-checkpoint Suite~B grid spanning strip-default models, dense scaling, a preserve-default Qwen4 generation, the 2025 foil, and controls.}}
  \label{tab:suitebfull}
  \begin{tdtable}
\par\begingroup\footnotesize
\setlength{\tabcolsep}{2.8pt}
\setlength{\parindent}{0pt}
\begin{tabular}{@{}lrrrrrrrrrr@{}}
\toprule
\multicolumn{1}{c}{} & \multicolumn{2}{c}{Direct} & \multicolumn{5}{c}{Think} & \multicolumn{3}{c}{Contrasts (pp)} \\
\cmidrule(lr){2-3} \cmidrule(lr){4-8} \cmidrule(lr){9-11}
Model & Nat. & Notes & Nat. & Subw. & Notes & User & Sys & $\Delta_{\mathrm{ID}}$ & $\Delta_{\mathrm{remap}}$ & BR $\Delta$ \\
\midrule
\addlinespace[2pt]
\multicolumn{11}{@{}l}{\textit{2026 stripping}} \\
Qwen3.5-35B-A3B & 78.15 & 96.67 & 3.33 & 15.93 & 50.74 & 26.30 & 12.96 & +12.59* & +47.41* & +29.26$^{\dagger}$ \\
Qwen3.5-9B & 18.52 & 30.74 & 5.19 & 10.37 & 29.26 & 16.30 & 25.56 & +5.19 & +24.07* & +7.78 \\
Gemma-4-12B-it & 88.15 & 100.00 & 26.67 & 93.33 & 99.26 & 99.63 & 82.22 & +66.67* & +72.59* & +6.30$^{\dagger}$ \\
Gemma-4-26B-A4B & 98.15 & 100.00 & 54.07 & 87.78 & 99.63 & 97.41 & 97.41 & +33.70* & +45.56* & +27.41$^{\dagger}$ \\
Granite-4.2-3B & 65.56 & 80.00 & 58.52 & 97.41 & 98.15 & 41.85 & 67.41 & +38.89* & +39.63* & +8.52$^{\dagger}$ \\
\addlinespace[2pt]
\multicolumn{11}{@{}l}{\textit{2026 dense scale}} \\
Qwen3.5-27B (D, strict) & 5.19 & 46.67 & 12.22 & 25.56 & 54.07 & \textemdash{} & \textemdash{} & +13.33$^{\dagger}$ & +41.85$^{\dagger}$ & +5.56 \\
Gemma-4-31B (D, strict) & 97.78 & 88.52 & 95.19 & 100.00 & 100.00 & \textemdash{} & \textemdash{} & +4.81$^{\dagger}$ & +4.81$^{\dagger}$ & +0.74 \\
\addlinespace[2pt]
\multicolumn{11}{@{}l}{\textit{2025 foil \& controls}} \\
Qwen3-8B (2025 foil) & 97.78 & 97.78 & 95.93 & 98.89 & 98.52 & 97.04 & 98.15 & +2.96 & +2.59 & \textemdash{} \\
Olmo-3-7B-Think & 58.89 & 76.67 & 70.00 & 70.00 & 82.22 & 77.41 & 78.15 & +0.00 & +12.22* & \textemdash{} \\
Phi-4-reasoning & 17.41 & 48.52 & 46.67 & 45.93 & 44.07 & 41.85 & 45.56 & -0.74 & -2.59 & \textemdash{} \\
GLM-4.7-Flash & 94.81 & 99.63 & 81.11 & 97.41 & 99.63 & 96.67 & 95.19 & +16.30$^{\dagger}$ & +18.52$^{\dagger}$ & \textemdash{} \\
\addlinespace[2pt]
\multicolumn{11}{@{}l}{\textit{2026 preserve-default generation (FP8, strict)}} \\
Qwen4-35B-A3B (FP8, strict) & 52.59 & \textemdash{} & 11.11 & 14.44 & 43.33 & \textemdash{} & \textemdash{} & +3.33 & +32.22$^{\dagger}$ & +47.04$^{\dagger}$ \\
\bottomrule
\end{tabular}\par\endgroup
\par{\footnotesize Complete 12-checkpoint Suite B accuracy (\%) across 3 seeds ($N=270$/arm, caps Direct 256, Think 4096). On Qwen4-35B-A3B (FP8), placing \texttt{<notes>} after its empty \texttt{<think></think>} header reaches 80.37\% (+69.26 pp), and cue-free Subword reaches 45.19\% (+17.41 pp). Phi-4-reasoning equivalence is unestablished after Holm TOST adjustment; Qwen3-8B foil is non-significant; $^{\dagger}$ marks nominal item-sign $p<0.05$. $^{*}$ Holm-adjusted $p<0.05$ across the 48 primary contrasts.}
  \end{tdtable}
\end{table}

%% file: tables/tab_a8_decomp.tex
\begin{table}[htbp]
  \caption{\textbf{Strict outcomes under Native and \texttt{<notes>}, with symmetric Shapley contributions.} Columns Nat U/W/C group Native replies that are unclosed, closed but wrong, or correct; each triple counts the \texttt{<notes>} outcomes in the same order. Cond.\ $=\tfrac12(q_A+q_B)(r_B-r_A)$ and Clos.\ $=\tfrac12(r_A+r_B)(q_B-q_A)$, rounded separately. Jointly closed pairs give accuracy (\%), row wins/losses and an exact item sign test over pooled seeds. Main uses presence penalty 0 (pen.=1.5 uses 1.5); 16k raises the cap from 4,096 to 16,384 tokens.}
  \label{tab:decomp}
  \begin{tdtable}
\par\begingroup\footnotesize
\setlength{\tabcolsep}{2.1pt}
\setlength{\parindent}{0pt}
\begin{tabular}{@{}lccccccc@{}}
\toprule
Suite B & Nat U & Nat W & Nat C & Cond. / Clos. (pp) & J.\ Cl. & Nat$\to$Notes (W/L) & Item W/L ($p$) \\
\midrule
Qwen3.5-35B (Main) & 81/0/60 & 45/0/75 & 7/0/2 & $+45.82$ / $+1.58$ & 77/270 & 2.6$\to$100.0 (75/0) & 48/0 ($7.1\times10^{-15}$) \\
Qwen3.5-35B (pen.=1.5) & 28/0/53 & 52/2/122 & 3/0/10 & $+64.10$ / $-0.39$ & 134/270 & 7.5$\to$98.5 (122/0) & 70/0 ($1.7\times10^{-21}$) \\
Qwen3.5-9B & 62/2/52 & 116/2/22 & 10/0/4 & $+37.60$ / $-13.90$ & 28/270 & 14.3$\to$92.9 (22/0) & 21/0 ($9.5\times10^{-7}$) \\
Gemma-4-12B-it & 0/0/1 & 0/0/197 & 0/2/70 & $+72.36$ / $+0.23$ & 269/270 & 26.8$\to$99.3 (197/2) & 89/0 ($3.2\times10^{-27}$) \\
Gemma-4-26B-A4B & 0/0/11 & 0/2/111 & 0/5/141 & $+40.20$ / $+3.13$ & 259/270 & 56.4$\to$97.3 (111/5) & 54/4 ($3.2\times10^{-12}$) \\
Granite-4.2-3B & 0/0/1 & 1/0/110 & 2/2/154 & $+40.21$ / $-0.59$ & 266/270 & 58.6$\to$99.2 (110/2) & 52/1 ($1.2\times10^{-14}$) \\
Qwen3.5-35B (BothRem.) & 53/0/79 & 2/0/8 & 8/0/120 & $+4.63$ / $+24.63$ & 128/270 & 93.8$\to$100.0 (8/0) & 8/0 ($0.0078$) \\
Qwen3.5-35B (16k) & 18/5/46 & 37/9/126 & 9/0/20 & $+59.37$ / $+1.00$ & 155/270 & 12.9$\to$94.2 (126/0) & 66/0 ($2.7\times10^{-20}$) \\
Qwen3.5-35B (BothRem., 16k) & 29/0/81 & 7/0/21 & 15/0/117 & $+12.28$ / $+19.94$ & 138/270 & 84.8$\to$100.0 (21/0) & 18/0 ($7.6\times10^{-6}$) \\
\bottomrule
\end{tabular}\par\endgroup
  \end{tdtable}
\end{table}

%% file: tables/tab_a_imprinting_full.tex
\begin{table}[htbp]
  \caption{\textbf{Exact cache swaps and factorial effects.} Bits select the first token, payload cache and turn-two cache from MaskB. Unselected components come from MaskA. Brackets give domain-stratified paired bootstrap 95\% intervals.}
  \label{tab:imprinting_full}
  \begin{tdtable}
\par\begingroup\footnotesize
\setlength{\tabcolsep}{10pt}
\setlength{\parindent}{0pt}
\begin{tabular}{@{}lrrrr@{}}
\toprule
Swap (\%) & Strict accuracy & Closure & Abstention & Confabulation \\
\midrule
\addlinespace[2pt]
\multicolumn{5}{@{}l}{\textit{Granite-4.2-3B ($N=80$)}} \\
C000 MaskA & 32.5 [23.8, 40.0] & 83.8 [75.0, 91.3] & 46.3 [38.8, 55.0] & 5.0 [1.3, 10.0] \\
C100 FirstTok & 28.8 [20.0, 37.5] & 75.0 [65.0, 83.8] & 42.5 [33.8, 51.3] & 3.8 [0.0, 8.8] \\
C010 Payload & 95.0 [90.0, 98.8] & 98.8 [96.3, 100.0] & 3.8 [0.0, 8.8] & 0.0 [0.0, 0.0] \\
C001 Turn 2 & 88.8 [81.3, 95.0] & 93.8 [87.5, 98.8] & 3.8 [0.0, 8.8] & 1.3 [0.0, 3.8] \\
C110 First + payload & 96.3 [91.3, 100.0] & 96.3 [91.3, 100.0] & 0.0 [0.0, 0.0] & 0.0 [0.0, 0.0] \\
C101 First + turn 2 & 61.3 [53.8, 68.8] & 70.0 [62.5, 77.5] & 2.5 [0.0, 6.3] & 6.3 [1.3, 11.3] \\
C011 Full cache & 97.5 [93.8, 100.0] & 97.5 [93.8, 100.0] & 0.0 [0.0, 0.0] & 0.0 [0.0, 0.0] \\
C111 MaskB & 96.3 [91.3, 100.0] & 96.3 [91.3, 100.0] & 0.0 [0.0, 0.0] & 0.0 [0.0, 0.0] \\
\addlinespace[2pt]
\multicolumn{5}{@{}l}{\textit{Gemma-4-12B-it ($N=40$)}} \\
C000 MaskA & 2.5 [0.0, 7.5] & 85.0 [72.5, 95.0] & 0.0 [0.0, 0.0] & 82.5 [70.0, 92.5] \\
C100 FirstTok & 2.5 [0.0, 7.5] & 85.0 [72.5, 95.0] & 0.0 [0.0, 0.0] & 82.5 [70.0, 92.5] \\
C010 Payload & 80.0 [67.5, 92.5] & 97.5 [92.5, 100.0] & 0.0 [0.0, 0.0] & 17.5 [7.5, 30.0] \\
C001 Turn 2 & 12.5 [2.5, 22.5] & 62.5 [47.5, 77.5] & 2.5 [0.0, 7.5] & 47.5 [32.5, 62.5] \\
C110 First + payload & 80.0 [67.5, 92.5] & 97.5 [92.5, 100.0] & 0.0 [0.0, 0.0] & 17.5 [7.5, 30.0] \\
C101 First + turn 2 & 12.5 [2.5, 22.5] & 62.5 [47.5, 77.5] & 2.5 [0.0, 7.5] & 47.5 [32.5, 62.5] \\
C011 Full cache & 97.5 [92.5, 100.0] & 100.0 [100.0, 100.0] & 0.0 [0.0, 0.0] & 2.5 [0.0, 7.5] \\
C111 MaskB & 97.5 [92.5, 100.0] & 100.0 [100.0, 100.0] & 0.0 [0.0, 0.0] & 2.5 [0.0, 7.5] \\
\bottomrule
\end{tabular}\par\endgroup
\par\begingroup\footnotesize
\setlength{\tabcolsep}{9pt}
\setlength{\parindent}{0pt}
\begin{tabular}{@{}lrrrr@{}}
\toprule
Marginal effect (pp) & Strict accuracy & Closure & Abstention & Confabulation \\
\midrule
\addlinespace[2pt]
\multicolumn{5}{@{}l}{\textit{Granite-4.2-3B ($N=80$)}} \\
First & -7.8 [-11.6, -4.1] & -9.1 [-12.8, -5.0] & -2.2 [-5.0, 0.6] & +0.9 [0.0, 2.2] \\
Payload & +43.4 [38.1, 48.8] & +16.6 [11.6, 21.9] & -22.8 [-26.9, -18.8] & -4.1 [-6.9, -1.6] \\
Turn 2 & +22.8 [17.8, 27.8] & +0.9 [-3.4, 5.6] & -21.6 [-25.6, -17.8] & -0.3 [-3.1, 2.2] \\
First $\times$ Payload & +15.6 [7.5, 23.1] & +14.4 [5.0, 23.1] & +0.6 [-5.0, 6.3] & -1.9 [-4.4, 0.0] \\
First $\times$ Turn 2 & -13.1 [-20.0, -5.6] & -6.9 [-13.1, 0.0] & +3.1 [-1.9, 8.1] & +3.1 [0.6, 6.3] \\
Payload $\times$ Turn 2 & -43.1 [-52.5, -33.8] & -3.1 [-11.9, 5.6] & +39.4 [31.3, 47.5] & +0.6 [-4.4, 6.3] \\
First $\times$ Payload $\times$ Turn 2 & +21.3 [7.5, 35.0] & +16.3 [2.5, 30.0] & +1.3 [-8.8, 11.3] & -6.3 [-12.5, -1.3] \\
\addlinespace[2pt]
\multicolumn{5}{@{}l}{\textit{Gemma-4-12B-it ($N=40$)}} \\
First & 0.0 [0.0, 0.0] & 0.0 [0.0, 0.0] & 0.0 [0.0, 0.0] & 0.0 [0.0, 0.0] \\
Payload & +81.3 [72.5, 88.8] & +25.0 [17.5, 32.5] & -1.3 [-3.8, 0.0] & -55.0 [-66.3, -43.8] \\
Turn 2 & +13.8 [5.0, 22.5] & -10.0 [-21.3, 2.5] & +1.3 [0.0, 3.8] & -25.0 [-36.3, -12.5] \\
First $\times$ Payload & 0.0 [0.0, 0.0] & 0.0 [0.0, 0.0] & 0.0 [0.0, 0.0] & 0.0 [0.0, 0.0] \\
First $\times$ Turn 2 & 0.0 [0.0, 0.0] & 0.0 [0.0, 0.0] & 0.0 [0.0, 0.0] & 0.0 [0.0, 0.0] \\
Payload $\times$ Turn 2 & +7.5 [-10.0, 25.0] & +25.0 [5.0, 45.0] & -2.5 [-7.5, 0.0] & +20.0 [-2.5, 42.5] \\
First $\times$ Payload $\times$ Turn 2 & 0.0 [0.0, 0.0] & 0.0 [0.0, 0.0] & 0.0 [0.0, 0.0] & 0.0 [0.0, 0.0] \\
\bottomrule
\end{tabular}\par\endgroup
\par{\footnotesize Granite-4.2-3B changed the first token on 46/80 items. Maximum pre-delimiter KV difference 0.0, 0 NaN layers, exact A/B matches 4/4 and 4/4. Gemma-4-12B-it changed the first token on 0/40 items. Maximum pre-delimiter KV difference 0.0, 0 NaN layers, exact A/B matches 4/4 and 4/4.}
  \end{tdtable}
\end{table}

%% file: tables/tab_6_circuit_d1_d2_d3.tex
\begin{table}[htbp]
  \caption{\textbf{Prefill and decode interventions.} Gemma-4-12B-it uses 3 seeds in Block A. Block B varies layer and head subsets. Block C measures target readability in nats.}
  \label{tab:circuit}
  \begin{tdtable}
\par\begingroup\footnotesize
\setlength{\tabcolsep}{3pt}
\setlength{\parindent}{0pt}
\begin{tabular}{@{}llrrrr@{}}
\toprule
A. Gemma-4-12B \texttt{thought} $2\times2$ & Layers & Python (\%) & All (\%) & Conf./Uncl. & Max $|\Delta|$ \\
\midrule
Native (unmasked) & -- & 6.67 & 53.33 & 89/23 & -- \\
MaskA thought-only (decode, markers open) & All 48L & 4.17 & 51.67 & 93/22 & -- \\
Control Rand-1 token (MaskB both) & All 48L & 5.00 & 52.08 & 95/19 & -- \\
MaskC core 2-tok [100,101] (thought open) & All 48L & 10.83 & 55.42 & 94/13 & -- \\
MaskC thought-only (prefill, markers open) & All 48L & 98.33 & 99.17 & 2/0 & -- \\
MaskB thought-only (both, markers open) & All 48L & 97.50 & 98.75 & 1/2 & 0.0 \\
MaskC 3-tok [100,45518,101] (prefill) & All 48L & 100.00 & 100.00 & 0/0 & -- \\
\bottomrule
\end{tabular}\par\endgroup
\vspace{4pt}
\par\begingroup\footnotesize
\setlength{\tabcolsep}{2.5pt}
\setlength{\parindent}{0pt}
\begin{tabular}{@{}lrrrr@{}}
\toprule
Block B: Prefill layer-band \& head-knockout strict acc. (\%) & Col. 1 & Col. 2 & Col. 3 & Col. 4 \\
\midrule
\addlinespace[2pt]
\multicolumn{5}{@{}l}{\textit{Granite-4.2-3B layer bands (Suite C $N=80$, Native 21.25\%)}} \\
Quartiles L0--9 / L10--19 / L20--29 / L30--39 & 96.25 & 32.50 & 22.50 & 11.25 \\
Halves L0--19 / L20--39 / L10--39 / All 40L MaskC & 100.00 & 12.50 & 42.50 & 98.75 \\
\addlinespace[2pt]
\multicolumn{5}{@{}l}{\textit{Granite-4.2-3B head knockout (held-out $N=40$, Native 12.50\%)}} \\
Top-4 / Top-8 / Top-16 / Top-32 discovery-ranked heads & 15.00 & 25.00 & 20.00 & 20.00 \\
Top-64 causal / Top-32 pure-attn / Native / AllHeads MaskC & 22.50 & 22.50 & 12.50 & 100.00 \\
\addlinespace[2pt]
\multicolumn{5}{@{}l}{\textit{Gemma-4-12B-it attention bands (Python $N=40$, Native 5.00\%)}} \\
Quartiles L0--11 / L12--23 / L24--35 / L36--47 & 10.00 & 55.00 & 5.00 & 7.50 \\
Halves L0--23 / L24--47 / SWA / full attention (all layers 97.50) & 92.50 & 20.00 & 87.50 & 5.00 \\
\bottomrule
\end{tabular}\par\endgroup
\vspace{4pt}
\par\begingroup\footnotesize
\setlength{\tabcolsep}{2.2pt}
\setlength{\parindent}{0pt}
\begin{tabular}{@{}lrrrrrr@{}}
\toprule
C. Forced prefix (nats) & Nat.\ Tgt & Str.\ Tgt & Tgt(N$-$S) & Tgt(N$-$Nt) & Abst(S$-$N) & Abst(N$-$Nt) \\
\midrule
Qwen3.5-35B-A3B ($n=45$) & -2.81 & -27.36 & +24.55 & -0.67 & +2.91 & +3.20 \\
Qwen3.5-9B ($n=45$) & -4.32 & -30.05 & +25.74 & -0.90 & +0.84 & -0.15 \\
Gemma-4-12B-it ($n=45$) & -5.36 & -40.66 & +35.29 & -0.35 & +9.18 & +8.81 \\
Gemma-4-26B-A4B ($n=41$) & -6.64 & -47.44 & +40.80 & -0.63 & +8.29 & +9.39 \\
Granite-4.2-3B ($n=39$) & -5.99 & -37.55 & +31.55 & -0.59 & +0.76 & -0.72 \\
\bottomrule
\end{tabular}\par\endgroup
\par{\footnotesize Block A masks all 48 layers, leaving reserved markers open in the thought-only arms. The maximum absolute difference covers prefill logits, non-target cache entries and decode logits on the audited MaskB arm (24/24 sequence matches). Block B lists interventions in column order. The sliding-window and full-attention subsets differ in size. Block C reports forced-prefix target and abstention log probabilities on failed items. N, S and Nt denote Native, Stripped and Notes.}
  \end{tdtable}
\end{table}

%% file: tables/tab_4_whitebox.tex
\begin{table}[htbp]
  \caption{Core white-box DualMask accuracy (\%) and secondary held-out interventions on Suite~C.}
  \label{tab:whitebox}
  \begin{tdtable}
\par\begingroup\footnotesize
\setlength{\tabcolsep}{2.5pt}
\setlength{\parindent}{0pt}
\begin{tabular}{@{}lrrr@{}}
\toprule
DualMask arm & Granite-4.2-3B & Gemma-4-12B-it & Qwen3.5-9B (hybrid) \\
\midrule
Native & 13.75 & 55.00 & 67.50 \\
A open & 12.50 & 53.75 & 66.25 \\
A both & 22.50 & 57.50 & 67.50 \\
C open & 95.00 & \textemdash{} & \textemdash{} \\
C both & 100.00 & \textemdash{} & \textemdash{} \\
B open & 97.50 & 52.50 & 42.50 \\
B both & 98.75 & 52.50 & 37.50 \\
Rand 2 & 20.00 & 52.50 & 66.25 \\
Subword & 88.75 & 100.00 & 65.00 \\
Neutral & 100.00 & 100.00 & 51.25 \\
Payload & 0.00 & 0.00 & 0.00 \\
Unclosed: Native / B both / Neutral & 24 / 1 / 0 & 7 / 5 / 0 & 6 / 50 / 38 \\
\addlinespace[2pt]
\multicolumn{4}{@{}l}{\textit{Mask contrasts (pp) with 95\% CIs}} \\
A open minus Native & -1.25\ [-8.75, 6.25] & -1.25\ [-6.25, 3.75] & -1.25\ [-11.25, 8.75] \\
A both minus Native & +8.75\ [0.00, 17.50] & +2.50\ [-3.75, 10.00] & +0.00\ [-8.75, 8.75] \\
C open minus Native & +81.25\ [72.50, 90.00] & \textemdash{} & \textemdash{} \\
C both minus Native & +86.25\ [78.75, 92.50] & \textemdash{} & \textemdash{} \\
B open minus A open & +85.00\ [77.50, 92.50] & -1.25\ [-6.25, 3.75] & -23.75\ [-35.00, -12.50] \\
B both minus A both & +76.25*\ [67.50, 85.00] & -5.00\ [-11.25, 0.00] & -30.00*\ [-43.75, -16.25] \\
B both minus Random & +78.75\ [71.25, 86.25] & +0.00\ [-5.00, 5.00] & -28.75\ [-42.50, -15.00] \\
\bottomrule
\end{tabular}\par\endgroup
\vspace{3pt}
\par\begingroup\footnotesize
\setlength{\tabcolsep}{2.5pt}
\setlength{\parindent}{0pt}
\begin{tabular}{@{}lrrrr@{}}
\toprule
\multicolumn{1}{c}{} & \multicolumn{2}{c}{Granite-4.2-3B} & \multicolumn{2}{c}{Gemma-4-12B-it} \\
\cmidrule(lr){2-3} \cmidrule(lr){4-5}
Held-out intervention & Shift (pp) [95\% CI] & $n$ & Shift (pp) [95\% CI] & $n$ \\
\midrule
Top-3 vs none & +0.00\ [0.00, 0.00] & 40 & +45.00\ [25.00, 65.00] & 20 \\
Top-3 vs random & -25.00*\ [-37.50, -12.50] & 40 & +50.00*\ [30.00, 70.00] & 20 \\
Neutral prefix & +82.50\ [70.00, 92.50] & 40 & +30.00\ [10.00, 50.00] & 20 \\
Provenance query & +0.00\ [0.00, 0.00] & 40 & -5.00\ [-15.00, 0.00] & 20 \\
Excise denial & -25.00\ [-75.00, 0.00] & 4 & +0.00\ [0.00, 0.00] & 2 \\
Notes, neutral prefix & -5.00\ [-12.50, 0.00] & 40 & +0.00\ [0.00, 0.00] & 20 \\
Notes, provenance query & -67.50\ [-82.50, -52.50] & 40 & +0.00\ [0.00, 0.00] & 20 \\
\bottomrule
\end{tabular}\par\endgroup
\par{\footnotesize DualMask reports full-sample accuracy (\%) at cap 1024; the Unclosed row counts replies out of 80. Neutral is \texttt{<notes>} padded to Subword length. $^{*}$ Holm-adjusted $p<0.05$ across the 48 primary contrasts.}
\par{\footnotesize Gemma-4-12B masks only the reserved IDs here, leaving ordinary \texttt{thought} open. See \cref{tab:circuit} for the matched-token intervention and \cref{app:protocol} for prefix definitions.}
  \end{tdtable}
\end{table}

%% file: tables/tab_5_causal_d6_d7.tex
\begin{table}[htbp]
  \caption{\textbf{The tags in the training history change Native recall on Qwen3-8B.} Five-seed wrapper LoRA and exploratory three-seed multi-turn GRPO (60 steps/seed).}
  \label{tab:causal_d67}
  \begin{tdtable}
\par\begingroup\scriptsize\renewcommand{\arraystretch}{0.95}
\setlength{\tabcolsep}{2.0pt}
\setlength{\parindent}{0pt}
\begin{tabular}{@{}lrrrrrrl@{}}
\toprule
LoRA Recipe (Qwen3-8B, 5 seeds) & SC Nat. & SB Nat. & SB Cl. & Uncl. & SB Sub. & SB Nts. & Per-seed SB Nat. (11--55) \\
\midrule
Preserve (\texttt{<think>}) & 100.00 & 97.33 & 97.33 & 0/450 & 95.33 & 70.44 & 98.9/97.8/98.9/94.4/96.7 \\
Preserve (\texttt{<notes>}, tags only) & 81.00 & 46.44 & 92.89 & 225/450 & 76.00 & 56.89 & 56.7/42.2/35.6/52.2/45.6 \\
Strip + AntiHalluc & 93.50 & 69.11 & 84.51 & 82/450 & 89.56 & 67.11 & 67.8/65.6/63.3/66.7/82.2 \\
\bottomrule
\end{tabular}\par\endgroup
\vspace{4pt}
\par\begingroup\scriptsize\renewcommand{\arraystretch}{0.95}
\setlength{\tabcolsep}{2.2pt}
\setlength{\parindent}{0pt}
\begin{tabular}{@{}lrrrrr@{}}
\toprule
Exploratory GRPO (60 steps, 3 seeds) & SC Nat. & SB Nat. & Str. Confab (s11/22/33) & Str. Abst. (s11/22/33) & Nat. Disav. (s11/22/33) \\
\midrule
RLVR Preserve Think & 99.58 & 98.15 & 34.58\% (30/26/27) & 65.00\% (49/54/53) & 11.25\% (7/12/8) \\
RLVR Strip Think & 99.58 & 98.52 & 25.42\% (10/19/32) & 74.58\% (70/61/48) & 19.17\% (13/17/16) \\
\bottomrule
\end{tabular}\par\endgroup
\par{\footnotesize SC denotes Suite~C; SB denotes Suite~B BothRemoved; SB Cl.\ denotes accuracy conditional on closure (AntiHalluc is the stripped-history abstention recipe). Part A uses 5 seeds and 17,570 matched target tokens per epoch. Notes minus Think changes SB Native accuracy by -50.89~pp (95\% paired $t$ CI [-62.1, -39.7], $p=0.000229$, two-sided seed sign $p=0.0625$). Non-closure accounts for -47.56~pp (93.4\%, 225/450 unclosed). Strip plus AntiHalluc changes accuracy by -28.22~pp (CI [-38.4, -18.1], $p=0.00152$). Part B uses pooled item-level tests (changes in pp: -9.17 stripped confabulation, $p=0.0213$; +9.58 abstention, $p=0.0133$; +7.92 Native disavowal, $p=0.0259$).}
  \end{tdtable}
\end{table}

%% file: tables/tab_3_lora.tex
\begin{table}[htbp]
  \caption{\textbf{Three-seed LoRA on Granite-4.2-3B and Qwen3-8B (Suite~C, $N=240$/arm).} Additional LoRA controls are archived in the supplementary repository.}
  \label{tab:lora}
  \begin{tdtable}
\par\begingroup\footnotesize
\setlength{\tabcolsep}{2.5pt}
\setlength{\parindent}{0pt}
\begin{tabular}{@{}lrrrr@{}}
\toprule
\multicolumn{1}{c}{} & \multicolumn{3}{c}{Think eval} & \multicolumn{1}{c}{Direct eval} \\
\cmidrule(lr){2-4} \cmidrule(lr){5-5}
Recipe (train mode) & Native & Subword & Notes & Direct Native \\
\midrule
\addlinespace[2pt]
\multicolumn{5}{@{}l}{\textit{Granite-4.2-3B cure}} \\
Base & 14.17 & 87.92 & 99.17 & 95.42 \\
Preserve & 100.00 & 100.00 & 100.00 & 100.00 \\
Strip Pure & 94.58 & 100.00 & 99.58 & 99.58 \\
Strip AntiHalluc & 80.00 & 98.33 & 95.83 & 52.08 \\
\addlinespace[2pt]
\multicolumn{5}{@{}l}{\textit{Qwen3-8B Direct-mode SFT}} \\
Base & 98.33 & 97.08 & 100.00 & 100.00 \\
Preserve & 100.00 & 100.00 & 100.00 & 100.00 \\
Strip Pure & 97.08 & 94.17 & 100.00 & 100.00 \\
Strip AntiHalluc & 94.17 & 91.67 & 100.00 & 100.00 \\
\addlinespace[2pt]
\multicolumn{5}{@{}l}{\textit{Qwen3-8B Turn-2 ThinkCoT SFT}} \\
Preserve ThinkCoT & 100.00 & 99.58 & 100.00 & 100.00 \\
Strip ThinkCoT & 19.17 & 34.17 & 87.08 & 99.17 \\
\bottomrule
\end{tabular}\par\endgroup
\vspace{3pt}
\par\begingroup\footnotesize
\setlength{\tabcolsep}{2.5pt}
\setlength{\parindent}{0pt}
\begin{tabular}{@{}lr@{}}
\toprule
Contrast (Think Native eval unless noted) & Shift (pp) [95\% CI] \\
\midrule
Granite Preserve minus Base & +85.83\ [82.50, 89.17] \\
Granite Preserve minus Strip AntiHalluc & +20.00*\ [15.00, 25.00] \\
Qwen Direct SFT Strip AntiHalluc minus Preserve & -5.83*\ [-9.17, -2.92] \\
Qwen ThinkCoT SFT Strip minus Preserve & -80.83\ [-83.33, -77.92] \\
Qwen ThinkCoT Strip, Notes minus Native & +67.92\ [62.92, 72.50] \\
Qwen ThinkCoT Strip, Subword minus Native & +15.00\ [10.42, 19.58] \\
\bottomrule
\end{tabular}\par\endgroup
\par{\footnotesize Full-sample primary accuracy (\%), averaged across 3 seeds (item-conditional CIs). Output cap 1024. $^{*}$ Holm-adjusted $p<0.05$ across the 48 primary contrasts.}
  \end{tdtable}
\end{table}

%% file: tables/tab_a3_deploy_matrix.tex
\begin{table}[htbp]
  \caption{Complete model $\times$ task benchmark accuracy (\%) and mean output tokens/episode across Stripped, Native, Subword, \texttt{<notes>}, and \texttt{[reasoning]} (covering all 8 CoT\_state models, BFCL~v3, No-Escape NatDes, NatDes-Clean, and GSM8K-Carryover).}
  \label{tab:deploy}
  \begin{tdtable}
\par\begingroup\scriptsize\renewcommand{\arraystretch}{0.96}
\setlength{\tabcolsep}{2.0pt}
\setlength{\parindent}{0pt}
\begin{tabular}{@{}lccccc@{}}
\toprule
Model ($n$/cand.) & Strip. (tok) & Nat. (tok) & Subw. (tok) & Notes (tok) & \texttt{[reas.]} (tok) \\
\midrule
\addlinespace[2pt]
\multicolumn{6}{@{}l}{\textit{BFCL v3 (200 $\times$ 3 seeds)}} \\
Gemma-4-12B-it & 39.2 (2959) & 26.3 (2360) & 37.3 (2969) & 37.3 (2921) & \textemdash{} \\
Qwen3.5-35B-A3B & 18.8 (1152) & 19.7 (1130) & 21.2 (1098) & 20.8 (1161) & \textemdash{} \\
Qwen3-8B (2025 foil) & 24.2 (4663) & 20.3 (3355) & 18.0 (3383) & 21.8 (4216) & \textemdash{} \\
\addlinespace[2pt]
\multicolumn{6}{@{}l}{\textit{CoT\_state (verbatim upstream, 200 $\times$ 3 seeds)}} \\
Gemma-4-12B-it & 71.5 (5041) & 62.8 (2356) & 67.3 (3392) & 72.2 (3690) & 76.0 (4299) \\
Gemma-4-26B-A4B & 87.0 (4669) & 85.7 (3104) & 82.5 (3800) & 49.2 (5475) & 54.7 (6489) \\
Gemma-4-31B (Dense) & 81.8 (2419) & 86.3 (1599) & 76.7 (2233) & 87.2 (2268) & 79.8 (2596) \\
Qwen3.5-35B-A3B & 55.5 (1309) & 57.2 (1095) & 65.3 (1499) & 56.2 (1822) & 65.2 (2165) \\
Qwen3.5-27B (Dense) & 76.2 (1453) & 72.8 (1134) & 75.0 (1345) & 74.8 (1776) & 75.7 (3071) \\
Qwen3.5-9B & 56.2 (2119) & 65.0 (1305) & 62.5 (1554) & 66.5 (1831) & 66.5 (2877) \\
Granite-4.2-3B & 22.5 (14964) & 46.0 (7249) & 52.0 (8302) & 47.7 (8422) & 49.3 (8873) \\
Qwen3-8B (2025 foil) & 46.3 (13047) & 73.3 (5318) & 73.3 (5774) & 76.5 (6224) & 78.8 (6483) \\
\addlinespace[2pt]
\multicolumn{6}{@{}l}{\textit{No-Escape NatDes (zero UNKNOWN escape, 3 seeds)}} \\
Gemma-4-12B-it (240/240) & 5.8 (897) & 46.2 (688) & 63.3 (661) & 79.0 (482) & 85.3 (449) \\
Gemma-4-26B-A4B (240/240) & 1.1 (445) & 70.8 (394) & 78.9 (336) & 85.0 (270) & 82.4 (301) \\
Qwen3.5-35B-A3B (69/240) & 0.0 (3554) & 15.0 (2736) & 18.4 (2520) & 15.0 (2659) & 19.3 (2554) \\
Qwen3-8B (2025 foil) (236/240) & 0.3 (1080) & 38.1 (915) & 38.1 (908) & 38.7 (1031) & 37.9 (1014) \\
\addlinespace[2pt]
\multicolumn{6}{@{}l}{\textit{Original NatDes-Clean (with escape, 3 seeds)}} \\
Gemma-4-12B-it (200/240) & 1.3 (1306) & 33.8 (1364) & 61.5 (1197) & 88.2 (776) & \textemdash{} \\
Gemma-4-26B-A4B (200/240) & 0.0 (1576) & 49.5 (1352) & 66.2 (909) & 71.5 (632) & \textemdash{} \\
Qwen3.5-35B-A3B (94/240) & 0.0 (3156) & 0.0 (2925) & 0.4 (2903) & 0.0 (2897) & \textemdash{} \\
Qwen3-8B (2025 foil) (200/240) & 0.0 (389) & 3.5 (342) & 3.5 (365) & 3.2 (367) & \textemdash{} \\
\addlinespace[2pt]
\multicolumn{6}{@{}l}{\textit{GSM8K-Carryover (problem visible in Turn 2, 3 seeds)}} \\
Gemma-4-12B-it (187/260) & 59.5 (790) & 92.9 (710) & 87.9 (1021) & 92.7 (715) & \textemdash{} \\
Gemma-4-26B-A4B (194/260) & 86.9 (1160) & 53.1 (2319) & 72.7 (1600) & 84.7 (1211) & \textemdash{} \\
Qwen3.5-35B-A3B (200/260) & 2.2 (3743) & 33.5 (3414) & 51.0 (3256) & 40.3 (3500) & \textemdash{} \\
Granite-4.2-3B (199/260) & 5.4 (1648) & 65.5 (1755) & 20.3 (2637) & 15.7 (2256) & \textemdash{} \\
Qwen3-8B (2025 foil) (200/260) & 87.8 (1008) & 95.5 (469) & 96.0 (749) & 96.0 (762) & \textemdash{} \\
\bottomrule
\end{tabular}\par\endgroup
\par{\footnotesize Complete accuracy (\%) and mean output tokens/episode matrix across all five multi-turn benchmark suites. No-Escape NatDes rows report regex accuracy across all four checkpoints (AST call-matching scores for Gemma-4-12B and Qwen3.5-35B appear in \cref{tab:bench} and differ by at most 0.14~pp).}
  \end{tdtable}
\end{table}

%% file: tables/tab_a_mask_controls.tex
\begin{table}[htbp]
  \caption{\textbf{Masks and controls for the paired tests.} Changes from Native in percentage points, with bootstrap 95\% intervals and two-sided exact McNemar $p$-values. GSM8K keeps the final-integer instruction.}
  \label{tab:mask_controls}
  \begin{tdtable}
\par\begingroup\footnotesize
\setlength{\tabcolsep}{9pt}
\setlength{\parindent}{0pt}
\begin{tabular}{@{}lrrrr@{}}
\toprule
Masks and controls vs. Native & Pass & $\Delta$ [CI] & W/L & $p$ \\
\midrule
GSM8K + rule: MaskC on non-tag tokens, L0--19 & 46/60 & -1.7 [-15.0, 11.7] & 7/8 & $1$ \\
NatDes: MaskC on \texttt{thought}, L0--23 & 22/40 & -2.5 [-20.0, 15.0] & 6/7 & $1$ \\
NatDes: MaskC on \texttt{thought}, all layers & 22/40 & -2.5 [-22.5, 15.0] & 7/8 & $1$ \\
NatDes: MaskB on \texttt{thought}, prefill L0--23 & 22/40 & -2.5 [-20.0, 12.5] & 5/6 & $1$ \\
NatDes: MaskC on 3 tag tokens, all layers & 19/40 & -10.0 [-30.0, 10.0] & 6/10 & $0.454$ \\
NatDes: MaskB on 3 tag tokens, all layers & 17/40 & -15.0 [-35.0, 5.0] & 5/11 & $0.21$ \\
NatDes: MaskC on a non-tag token, L0--23 & 18/40 & -12.5 [-32.5, 7.5] & 7/12 & $0.359$ \\
NatDes: MaskC on 3 non-tag tokens, all layers & 17/40 & -15.0 [-35.0, 5.0] & 6/12 & $0.238$ \\
\bottomrule
\end{tabular}\par\endgroup
  \end{tdtable}
\end{table}

%% file: tables/tab_a_decouple_full.tex
\begin{table}[htbp]
  \caption{\textbf{Paired downstream contrasts.} Changes and their bootstrap 95\% intervals are in percentage points. Tests use two-sided exact McNemar probabilities. EOS/cap counts termination reasons.}
  \label{tab:decouple_full}
  \begin{tdtable}
\par\begingroup\footnotesize\renewcommand{\arraystretch}{0.93}
\setlength{\tabcolsep}{13pt}
\setlength{\parindent}{0pt}
\begin{tabular}{@{}lrrrrrrr@{}}
\toprule
GSM8K & Pass & Closed & EOS/cap & Gold/T1 & Rule & Render & Interaction \\
\midrule
Native & 59/60 & 60 & 60/0 & 0/0 & +20.0 & 0.0 & 0.0 \\
MaskC & 57/60 & 59 & 59/1 & 1/1 & +42.5 & -25.8 & +45.0 \\
\texttt{<notes>} & 57/60 & 59 & 59/1 & 1/1 & +48.3 & -31.7 & +56.7 \\
UserMem & 9/60 & 58 & 58/2 & 48/48 & +17.5 & -80.8 & -5.0 \\
\bottomrule
\end{tabular}\par\endgroup
\par\begingroup\footnotesize\renewcommand{\arraystretch}{0.93}
\setlength{\tabcolsep}{9pt}
\setlength{\parindent}{0pt}
\begin{tabular}{@{}llrrrrrr@{}}
\toprule
GSM8K & Reference & $\Delta$ & 95\% CI & W/L & $p$ & Closure & Cond. acc. \\
\midrule
Native & Same + rule & +20.0 & [10.0, 30.0] & 12/0 & $4.9\times10^{-4}$ & +6.1 & +13.9 \\
MaskC & Same + rule & +65.0 & [51.7, 78.3] & 40/1 & $3.8\times10^{-11}$ & +21.1 & +43.9 \\
MaskC & Native & -3.3 & [-8.3, 0.0] & 0/2 & $0.5$ & -1.6 & -1.7 \\
MaskC & Native + rule & +16.7 & [5.0, 28.3] & 12/2 & $0.0129$ & +4.5 & +12.2 \\
\texttt{<notes>} & Same + rule & +76.7 & [65.0, 86.7] & 46/0 & $2.8\times10^{-14}$ & +12.0 & +64.7 \\
\texttt{<notes>} & Native & -3.3 & [-8.3, 0.0] & 0/2 & $0.5$ & -1.6 & -1.7 \\
\texttt{<notes>} & Native + rule & +16.7 & [5.0, 28.3] & 12/2 & $0.0129$ & +4.5 & +12.2 \\
UserMem & Same + rule & +15.0 & [6.7, 25.0] & 9/0 & $3.9\times10^{-3}$ & -0.3 & +15.3 \\
UserMem & Native & -83.3 & [-91.7, -73.3] & 0/50 & $1.8\times10^{-15}$ & -1.9 & -81.4 \\
UserMem & Native + rule & -63.3 & [-75.0, -51.7] & 0/38 & $7.3\times10^{-12}$ & +1.7 & -65.0 \\
\addlinespace[2pt]
\multicolumn{8}{@{}l}{\textit{NatDes ($N=40$). MaskC targets \texttt{thought} at every layer.}} \\
Bare (16) & Native & -17.5 & [-32.5, -2.5] & 2/9 & $0.0654$ & 0.0 & -17.5 \\
Bare (16) & MaskC & -15.0 & [-35.0, 5.0] & 5/11 & $0.21$ & 0.0 & -15.0 \\
Native (23) & Bare & +17.5 & [2.5, 32.5] & 9/2 & $0.0654$ & 0.0 & +17.5 \\
Native (23) & MaskC & +2.5 & [-17.5, 22.5] & 8/7 & $1$ & 0.0 & +2.5 \\
\texttt{<draft>} (30) & Bare & +35.0 & [15.0, 52.5] & 17/3 & $2.6\times10^{-3}$ & 0.0 & +35.0 \\
\texttt{<draft>} (30) & Native & +17.5 & [0.0, 35.0] & 11/4 & $0.118$ & 0.0 & +17.5 \\
\texttt{<draft>} (30) & MaskC & +20.0 & [5.0, 35.0] & 10/2 & $0.0386$ & 0.0 & +20.0 \\
Header + sep. (33) & Bare & +42.5 & [25.0, 60.0] & 18/1 & $7.6\times10^{-5}$ & 0.0 & +42.5 \\
Header + sep. (33) & Native & +25.0 & [10.0, 42.5] & 12/2 & $0.0129$ & 0.0 & +25.0 \\
Header + sep. (33) & MaskC & +27.5 & [10.0, 45.0] & 13/2 & $0.0074$ & 0.0 & +27.5 \\
\texttt{<notes>} (38) & Bare & +55.0 & [40.0, 70.0] & 22/0 & $4.8\times10^{-7}$ & 0.0 & +55.0 \\
\texttt{<notes>} (38) & Native & +37.5 & [20.0, 55.0] & 16/1 & $2.7\times10^{-4}$ & 0.0 & +37.5 \\
\texttt{<notes>} (38) & MaskC & +40.0 & [25.0, 55.0] & 16/0 & $3.1\times10^{-5}$ & 0.0 & +40.0 \\
\bottomrule
\end{tabular}\par\endgroup
\par\begingroup\footnotesize\renewcommand{\arraystretch}{0.93}
\setlength{\tabcolsep}{9pt}
\setlength{\parindent}{0pt}
\begin{tabular}{@{}llrrrrrr@{}}
\toprule
Replay ($n=24$) & Ref. & Pass [CI \%] & EOS/cap & Imit. & $\Delta$ [CI] & W/L & $p$ \\
\midrule
Native Strict & Native & 22 [79.2, 100.0] & 23/1 & 0 & 0.0 [0.0, 0.0] & 0/0 & $1$ \\
Notes Strict & Native & 3 [0.0, 25.0] & 22/2 & 22 & -79.2 [-91.7, -66.7] & 0/10 & $2.0\times10^{-3}$ \\
Reasoning Strict & Native & 11 [29.2, 62.5] & 24/0 & 21 & -45.8 [-66.7, -25.0] & 0/8 & $0.0078$ \\
UserMem Strict & Native & 22 [79.2, 100.0] & 24/0 & 0 & 0.0 [-12.5, 12.5] & 1/1 & $1$ \\
Native Guard & Native & 22 [79.2, 100.0] & 23/1 & 0 & 0.0 [0.0, 0.0] & 0/0 & $1$ \\
Notes Guard & Native & 22 [79.2, 100.0] & 22/2 & 22 & 0.0 [-12.5, 12.5] & 1/1 & $1$ \\
Notes Guard & Strict & 22 [79.2, 100.0] & 22/2 & 22 & +79.2 [66.7, 91.7] & 10/0 & $2.0\times10^{-3}$ \\
Reasoning Guard & Native & 23 [87.5, 100.0] & 24/0 & 21 & +4.2 [0.0, 12.5] & 1/0 & $1$ \\
Reasoning Guard & Strict & 23 [87.5, 100.0] & 24/0 & 21 & +50.0 [29.2, 70.8] & 9/0 & $3.9\times10^{-3}$ \\
UserMem Guard & Native & 22 [79.2, 100.0] & 24/0 & 0 & 0.0 [-12.5, 12.5] & 1/1 & $1$ \\
\bottomrule
\end{tabular}\par\endgroup
\par\begingroup\footnotesize\renewcommand{\arraystretch}{0.93}
\setlength{\tabcolsep}{5pt}
\setlength{\parindent}{0pt}
\begin{tabular}{@{}llrrrrrrrr@{}}
\toprule
Loop (60 ep.) & Ref. & Pass [CI \%] & EOS/cap & U/N & Imit. & $\Delta$ & CI & W/L & $p$ \\
\midrule
Native & Native & 49 [71.7, 91.7] & 441/37 & 46/46 & 0 & 0.0 & [0.0, 0.0] & 0/0 & $1$ \\
Native & Strict & 49 [71.7, 91.7] & 441/37 & 46/46 & 0 & +36.7 & [20.0, 53.3] & 27/5 & $1.1\times10^{-4}$ \\
Notes + Strict & Native & 27 [33.3, 58.3] & 397/82 & 260/260 & 247 & -36.7 & [-53.3, -20.0] & 5/27 & $1.1\times10^{-4}$ \\
Notes + ClosingGuard & Native & 52 [78.3, 95.0] & 448/30 & 31/286 & 317 & +5.0 & [-8.3, 18.3] & 10/7 & $0.629$ \\
Notes + ClosingGuard & Strict & 52 [78.3, 95.0] & 448/30 & 31/286 & 317 & +41.7 & [26.7, 56.7] & 28/3 & $4.6\times10^{-6}$ \\
UserMem & Native & 45 [63.3, 85.0] & 446/32 & 75/75 & 0 & -6.7 & [-20.0, 6.7] & 7/11 & $0.481$ \\
UserMem & Strict & 45 [63.3, 85.0] & 446/32 & 75/75 & 0 & +30.0 & [15.0, 45.0] & 23/5 & $9.1\times10^{-4}$ \\
\bottomrule
\end{tabular}\par\endgroup
\par{\footnotesize\renewcommand{\arraystretch}{0.93} GSM8K drops the final-integer instruction. Gold/T1 counts replies whose sole extracted integer matches the gold/Turn-1 final answer (distinct from the selector's full-string integer-only feature, 45/60 for UserMem). Rule and Render split the total change from Native with the rule by Shapley value. Closure and conditional accuracy split paired changes. NatDes parentheses give hits. All arms closed (40/0 EOS/cap each). Native and Notes reproduced their archived outcomes item by item. Replay uses 12 clusters. 24/24 Native prompt lengths differed from the earlier archive. Exact cluster intervals describe turn scores, with W/L and $p$ for passing both turns. U/N counts unclosed turns under the active/native parser. Imit.\ counts turns with an alternative closer. Replay uses SDPA. The loop uses vLLM 0.35.0 (context 20,480) and 10,000 bootstrap draws. Total replay and loop violations: 0.}
  \end{tdtable}
\end{table}

%% file: tables/tab_a_renderguard_21cells.tex
\begin{table}[htbp]
  \caption{\textbf{Held-out accuracy across 21 cells.} Accuracy is in percent. Losses and changes are in points. The upper block uses $k=16$.}
  \label{tab:renderguard_cells}
  \begin{tdtable}
\par\begingroup\fontsize{9}{10}\selectfont\renewcommand{\arraystretch}{0.89}
\setlength{\tabcolsep}{3.8pt}
\setlength{\parindent}{0pt}
\begin{tabular}{@{}llrrrrrrl@{}}
\toprule
Task & Model & $N$ & Native & Guard & Select & Oracle & $<-5$ (G/S) & Telemetry \\
\midrule
BFCL & Qwen3-8B & 200 & 20.2 & 20.1 & 21.0 & 24.1 & 0/0 & late abstention \\
BFCL & Qwen3.5-35B-A3B & 200 & 19.6 & 19.6 & 20.2 & 21.2 & 0/0 & late abstention \\
BFCL & Gemma-4-12B-it & 200 & 26.2 & 26.2 & 37.4 & 39.0 & 0/0 & late abstention \\
GSM8K & Qwen3-8B & 200 & 95.5 & 95.5 & 95.4 & 96.0 & 2/3 & abstain, integer, unclosed \\
GSM8K & Qwen3.5-35B-A3B & 200 & 33.5 & 43.4 & 46.1 & 51.1 & 0/0 & abstain, integer, unclosed \\
GSM8K & Gemma-4-12B-it & 187 & 92.9 & 91.8 & 92.8 & 93.0 & 24/2 & abstain, integer, unclosed \\
GSM8K & Gemma-4-26B-A4B-it & 194 & 53.1 & 77.7 & 84.3 & 87.0 & 0/0 & abstain, integer, unclosed \\
GSM8K & Granite-4.2-3B & 199 & 65.5 & 65.5 & 65.5 & 65.5 & 0/0 & abstain, integer, unclosed \\
NatDes & Qwen3-8B & 236 & 38.2 & 38.2 & 38.1 & 38.7 & 0/0 & unclosed \\
NatDes & Qwen3.5-35B-A3B & 69 & 14.9 & 17.7 & 17.2 & 19.5 & 0/0 & abstain, unclosed \\
NatDes & Gemma-4-12B-it & 240 & 46.3 & 46.3 & 82.7 & 85.3 & 0/0 & abstain, unclosed \\
NatDes & Gemma-4-26B-A4B-it & 240 & 70.8 & 71.6 & 82.0 & 85.0 & 0/0 & unclosed \\
CoT\_state & Qwen3-8B & 200 & 73.3 & 73.3 & 75.6 & 78.9 & 0/0 & none \\
CoT\_state & Qwen3.5-27B & 200 & 72.8 & 72.8 & 74.7 & 76.2 & 0/0 & none \\
CoT\_state & Qwen3.5-35B-A3B & 200 & 57.2 & 57.2 & 62.6 & 65.5 & 0/0 & none \\
CoT\_state & Qwen3.5-9B & 200 & 65.0 & 65.0 & 64.0 & 66.8 & 0/20 & none \\
CoT\_state & Gemma-4-12B-it & 200 & 62.8 & 62.8 & 72.0 & 76.0 & 0/0 & none \\
CoT\_state & Gemma-4-26B-A4B-it & 200 & 85.6 & 85.6 & 85.7 & 87.0 & 0/0 & none \\
CoT\_state & Gemma-4-31B-it & 200 & 86.4 & 86.4 & 84.9 & 87.2 & 0/32 & none \\
CoT\_state & Granite-4.2-3B & 200 & 46.0 & 46.0 & 48.9 & 52.0 & 0/0 & none \\
CoT\_state loop & Gemma-4-26B-A4B-it & 60 & 81.9 & 84.6 & 82.3 & 86.9 & 6/9 & unclosed \\
\bottomrule
\end{tabular}\par\endgroup
\par\smallskip{\centering\fontsize{9}{10}\selectfont\renewcommand{\arraystretch}{0.89}\bfseries Subgroup macros \& threshold sensitivity ($k=16$)\par}
\par\begingroup\fontsize{9}{10}\selectfont\renewcommand{\arraystretch}{0.89}
\setlength{\tabcolsep}{14.5pt}
\setlength{\parindent}{0pt}
\begin{tabular}{@{}lrrrrr@{}}
\toprule
Matched cells (\%) & Native & Guard & \texttt{[reasoning]} & Select & Oracle \\
\midrule
Active telemetry (13 cells) & 50.67 & 53.72 & -- & 58.84 & 60.93 \\
No-telemetry fallback (8 cells) & 68.64 & 68.64 & -- & 71.05 & 73.69 \\
Common \texttt{[reasoning]} (12 cells) & 59.94 & 60.25 & 64.24 (2 rev.) & 65.70 (0 rev.) & 68.17 \\
\bottomrule
\end{tabular}\par\endgroup
\par\begingroup\fontsize{9}{10}\selectfont\renewcommand{\arraystretch}{0.89}
\setlength{\tabcolsep}{12pt}
\setlength{\parindent}{0pt}
\begin{tabular}{@{}lrrrrrr@{}}
\toprule
Guard (21 cells) & Macro (\%) & Active-13 (\%) & Min $\Delta$ & Rev. & Splits $<-5$ & Worst split \\
\midrule
RenderGuard $\tau=0.10$ & 58.74 & 52.65 & -0.70 & 0 & 26 & -13.64 \\
RenderGuard $\tau=0.15$ & 59.40 & 53.72 & -1.09 & 0 & 32 & -34.50 \\
RenderGuard $\tau=0.20$ & 59.70 & 54.19 & -0.92 & 0 & 31 & -13.64 \\
\bottomrule
\end{tabular}\par\endgroup
\par\begingroup\footnotesize\renewcommand{\arraystretch}{0.93}
\setlength{\tabcolsep}{17pt}
\setlength{\parindent}{0pt}
\begin{tabular}{@{}rlrrrrr@{}}
\toprule
$k$ & Policy & Cells & Macro (\%) & Min $\Delta$ (pp) & Reversals & Regret (pp) \\
\midrule
8 & Stripped & 20 & 41.39 & -69.65 & 11 & 23.31 \\
8 & Native & 21 & 57.50 & 0.00 & 0 & 8.25 \\
8 & \texttt{<notes>} & 21 & 57.22 & -49.80 & 3 & 8.53 \\
8 & Subword & 20 & 57.85 & -45.21 & 3 & 6.85 \\
8 & \texttt{[reasoning]} & 12 & 64.19 & -31.01 & 2 & 3.92 \\
8 & RenderGuard & 21 & 59.20 & -0.72 & 0 & 6.55 \\
8 & RenderSelect & 21 & 62.80 & -1.44 & 0 & 2.95 \\
8 & Oracle & 21 & 65.75 & 0.00 & 0 & 0.00 \\
16 & Stripped & 20 & 41.40 & -69.67 & 11 & 23.34 \\
16 & Native & 21 & 57.52 & 0.00 & 0 & 8.28 \\
16 & \texttt{<notes>} & 21 & 57.23 & -49.79 & 3 & 8.57 \\
16 & Subword & 20 & 57.88 & -45.29 & 3 & 6.86 \\
16 & \texttt{[reasoning]} & 12 & 64.24 & -30.97 & 2 & 3.93 \\
16 & RenderGuard & 21 & 59.40 & -1.09 & 0 & 6.39 \\
16 & RenderSelect & 21 & 63.49 & -1.43 & 0 & 2.30 \\
16 & Oracle & 21 & 65.80 & 0.00 & 0 & 0.00 \\
32 & Stripped & 20 & 41.40 & -69.70 & 11 & 23.41 \\
32 & Native & 21 & 57.54 & 0.00 & 0 & 8.37 \\
32 & \texttt{<notes>} & 21 & 57.24 & -49.80 & 3 & 8.68 \\
32 & Subword & 20 & 57.89 & -45.36 & 2 & 6.93 \\
32 & \texttt{[reasoning]} & 12 & 64.24 & -31.04 & 2 & 4.02 \\
32 & RenderGuard & 21 & 59.67 & -0.80 & 0 & 6.24 \\
32 & RenderSelect & 21 & 63.98 & -0.93 & 0 & 1.94 \\
32 & Oracle & 21 & 65.92 & 0.00 & 0 & 0.00 \\
\bottomrule
\end{tabular}\par\endgroup
\par{\footnotesize\renewcommand{\arraystretch}{0.93} G/S counts Guard/Select losses below $-5$ pp vs. Native in 200 splits per cell. Each split holds out $N-k$ IDs. Loop choices (ClosingGuard/Native/UserMem/Strict) were 150/44/6/0 for Guard and 109/82/9/0 for Select. Guard pruned Strict on 200/200 splits. Reversals count cell means below Native by more than 5 pp.}
  \end{tdtable}
\end{table}

%% file: tables/tab_a1_holm48.tex
\begin{table}[htbp]
  \caption{\textbf{All 48 primary contrasts with Holm correction.} The family has 47 observed tests and one $p=1.0$ placeholder (No.~28) and was not externally pre-registered.}
  \label{tab:holm}
  \begin{tdtable}
\par\begingroup\footnotesize\renewcommand{\arraystretch}{0.86}
\setlength{\tabcolsep}{2.0pt}
\setlength{\parindent}{0pt}
\begin{tabular}{@{}rlrrl@{}}
\toprule
No. & Hypothesis & Raw $p$ & Holm $p$ & Reject \\
\midrule
1 & Suite B $\Delta_{\mathrm{remap}}$: Qwen3.5-35B-A3B$^{\dagger}$ & 1.1134e-18 & 4.565e-17 & Yes \\
2 & Suite B $\Delta_{\mathrm{ID}}$: Qwen3.5-35B-A3B$^{\dagger}$ & 5.7742e-08 & 1.9632e-06 & Yes \\
3 & Suite B $\Delta_{\mathrm{think}}$: Qwen3.5-35B-A3B$^{\dagger}$ & 9.9999e-06 & 0.00031 & Yes \\
4 & Suite B $\Delta_{\mathrm{remap}}$: Qwen3.5-9B & 2.7169e-08 & 9.509e-07 & Yes \\
5 & Suite B $\Delta_{\mathrm{ID}}$: Qwen3.5-9B & 0.03469 & 0.55503 & No \\
6 & Suite B $\Delta_{\mathrm{think}}$: Qwen3.5-9B & 0.01264 & 0.2528 & No \\
7 & Suite B $\Delta_{\mathrm{remap}}$: Gemma-4-12B-it & 3.2312e-27 & 1.454e-25 & Yes \\
8 & Suite B $\Delta_{\mathrm{ID}}$: Gemma-4-12B-it & 1.1374e-24 & 5.0044e-23 & Yes \\
9 & Suite B $\Delta_{\mathrm{think}}$: Gemma-4-12B-it & 9.9999e-06 & 0.00031 & Yes \\
10 & Suite B $\Delta_{\mathrm{remap}}$: Gemma-4-26B-A4B & 4.3368e-19 & 1.8648e-17 & Yes \\
11 & Suite B $\Delta_{\mathrm{ID}}$: Gemma-4-26B-A4B & 3.1582e-10 & 1.1369e-08 & Yes \\
12 & Suite B $\Delta_{\mathrm{think}}$: Gemma-4-26B-A4B & 9.9999e-06 & 0.00031 & Yes \\
13 & Suite B $\Delta_{\mathrm{remap}}$: Granite-4.2-3B & 1.6498e-13 & 6.2692e-12 & Yes \\
14 & Suite B $\Delta_{\mathrm{ID}}$: Granite-4.2-3B & 4.4326e-14 & 1.7287e-12 & Yes \\
15 & Suite B $\Delta_{\mathrm{think}}$: Granite-4.2-3B & 0.00011 & 0.00308 & Yes \\
16 & Suite B $\Delta_{\mathrm{remap}}$: Qwen3-8B (2025 foil) & 0.22656 & 1 & No \\
17 & Suite B $\Delta_{\mathrm{ID}}$: Qwen3-8B (2025 foil) & 0.146 & 1 & No \\
18 & Suite B $\Delta_{\mathrm{think}}$: Qwen3-8B (2025 foil) & 0.14648 & 1 & No \\
19 & Suite B $\Delta_{\mathrm{remap}}$: Olmo-3-7B-Think & 0.0022214 & 0.048872 & Yes \\
20 & Suite B $\Delta_{\mathrm{ID}}$: Olmo-3-7B-Think & 1 & 1 & No \\
21 & Suite B $\Delta_{\mathrm{think}}$: Olmo-3-7B-Think & 0.33688 & 1 & No \\
22 & Preserver TOST ($\Delta_{\mathrm{ID}}$, $\pm 10$ pp): Olmo-3-7B-Think & 0.005342 & 0.11218 & No \\
23 & Preserver TOST ($\Delta_{\mathrm{ID}}$, $\pm 10$ pp): Phi-4-reasoning & 0.01403 & 0.26657 & No \\
24 & Preserver TOST ($\Delta_{\mathrm{ID}}$, $\pm 10$ pp): GLM-4.7-Flash & 0.98095 & 1 & No \\
\bottomrule
\end{tabular}\par\endgroup
\vspace{2pt}
\par\begingroup\footnotesize\renewcommand{\arraystretch}{0.86}
\setlength{\tabcolsep}{2.0pt}
\setlength{\parindent}{0pt}
\begin{tabular}{@{}rlrrl@{}}
\toprule
No. & Hypothesis & Raw $p$ & Holm $p$ & Reject \\
\midrule
25 & NatDes-Clean: Qwen3.5-35B-A3B & 1 & 1 & No \\
26 & NatDes-Clean: Gemma-4-12B-it & 1.8976e-47 & 9.1086e-46 & Yes \\
27 & NatDes-Clean: Gemma-4-26B-A4B & 1.9577e-17 & 7.831e-16 & Yes \\
28 & NatDes-Clean: Granite-4.2-3B$^{\ddagger}$ & 1 & 1 & No \\
29 & NatDes-Clean: Qwen3-8B (2025 foil) & 0.80362 & 1 & No \\
30 & GSM8K-Carryover: Qwen3.5-35B-A3B & 0.027379 & 0.46544 & No \\
31 & GSM8K-Carryover: Gemma-4-12B-it & 1 & 1 & No \\
32 & GSM8K-Carryover: Gemma-4-26B-A4B & 2.1067e-27 & 9.691e-26 & Yes \\
33 & GSM8K-Carryover: Granite-4.2-3B & 1.4237e-37 & 6.6915e-36 & Yes \\
34 & GSM8K-Carryover: Qwen3-8B (2025 foil) & 1 & 1 & No \\
35 & BFCL v3: Qwen3.5-35B-A3B & 0.74283 & 1 & No \\
36 & BFCL v3: Gemma-4-12B-it & 6.9738e-08 & 2.3014e-06 & Yes \\
37 & BFCL v3: Qwen3-8B (2025 foil) & 0.33678 & 1 & No \\
38 & CoT\_state: Qwen3-8B (2025 foil) & 0.01439 & 0.26657 & No \\
39 & CoT\_state: Qwen3.5-9B & 0.3584 & 1 & No \\
40 & CoT\_state: Qwen3.5-35B-A3B & 0.0011086 & 0.027716 & Yes \\
41 & CoT\_state: Gemma-4-12B-it & 1.9074e-07 & 6.1037e-06 & Yes \\
42 & LoRA Preserve vs AntiHalluc: Granite-4.2-3B & 7.276e-12 & 2.6921e-10 & Yes \\
43 & LoRA Direct AntiHalluc vs Preserve: Qwen3-8B & 0.00024414 & 0.0063477 & Yes \\
44 & DualMask B vs A (both): Granite-4.2-3B$^{\dagger}$ & 8.6736e-19 & 3.6429e-17 & Yes \\
45 & Steering vs random: Granite-4.2-3B & 0.0019531 & 0.046875 & Yes \\
46 & DualMask B vs A (both): Gemma-4-12B-it & 0.21875 & 1 & No \\
47 & Steering vs random: Gemma-4-12B-it & 0.0019531 & 0.046875 & Yes \\
48 & DualMask B vs A (both): Qwen3.5-9B & 0.00018217 & 0.0049185 & Yes \\
\bottomrule
\end{tabular}\par\endgroup
\par{\footnotesize Holm rejected 27/48 slots and 23/44 after excluding early observations. $^{\dagger}$ marks early observations. $^{\ddagger}$ marks zero eligible traces, retained with a conservative unit probability. $\Delta_{\mathrm{think}}$ is the gain from \texttt{<notes>} over Native with thinking minus the same gain without it.}
\par{\footnotesize Qwen3-8B Direct-SFT Strip AntiHalluc minus Preserve was -5.83 pp (raw $p=0.00024414$, Holm $p=0.0063477$).}
  \end{tdtable}
\end{table}